%% file: main.tex
\PassOptionsToPackage{table,dvipsnames}{xcolor}
\documentclass{applemlr}

\input{apple_preamble}

\usepackage{url}
\usepackage{bbm}
\usepackage{listings}

\newcommand{\ourmodel}{SimpleFold2}
\newcommand{\pairformer}{Pairformer}
\newcommand{\hextext}[2]{{\color[HTML]{#1}#2}}

\definecolor{sf2teal}{RGB}{22,139,131}
\definecolor{gtmagenta}{RGB}{214,52,138}
\definecolor{sf2blue}{RGB}{83,134,196}
\definecolor{sf2amber}{RGB}{233,162,59}

\lstdefinestyle{odecode}{
  language=Python,
  basicstyle=\ttfamily\footnotesize,
  keywordstyle=\color{blue!55!black}\bfseries,
  emph={v_theta,pairwise,normal},
  emphstyle=\color{teal!55!black},
  columns=fullflexible,
  keepspaces=true,
  showstringspaces=false,
  aboveskip=0.5em,
  belowskip=0.3em
}

\title{SimpleFold2: Efficient Biomolecular Co-folding with Transformers}

\author[*]{Yuyang Wang}
\author[*\dagger]{Rohit Dilip}
\author{Joshua M. Susskind}
\author{Miguel Ángel Bautista}

\affiliation{Apple}

\contribution[*]{Joint first authorship}
\contribution[\dagger]{Work done while interning at Apple}

\abstract{
Biomolecular co-folding models jointly predict the 3D atomic structure of systems where a protein interacts with other proteins, ligands, and nucleic acids. Most modern co-folding models build on the AlphaFold architecture, which designed bespoke components like pair representations, triangle updates, and deep MSA encodings. In this work, we ask if co-folding models require these domain specific components or can instead be designed as general purpose generative models. We introduce \ourmodel{}, a flow matching model for co-folding built exclusively using general purpose transformer blocks. Similar to text-to-image generation, we use pre-trained protein language models (pLMs) to embed sequence information, and its structure generator does not incorporate triangle updates, template stacks, recycling, or equivariant modules. Because every layer in its generator is ordinary attention or an MLP, it inherits the compute efficiency of modern transformer architectures. We scale \ourmodel{} to 3B parameters and demonstrate strong performance on protein-ligand co-folding and competitive performance on monomers. We then show how the efficiency of \ourmodel{} leads to strong test-time scaling behavior. Overall, \ourmodel{}'s architecture is highly efficient on modern hardware: \ourmodel{} requires $0.3 \times$ the memory of AlphaFold-style models, runs $10 \times$ faster for $1700$-residue complexes, and can predict the structure of a $4{,}960$-token complex on a single NVIDIA H100 GPU in $42$\,s per sample using $46$\,GB of memory including its pLMs, a task well beyond most comparable methods.
}

\metadata[Code]{\url{https://github.com/apple-aiml-research/ml-simplefold}}
\metadata[Correspondence]{\sffamily Yuyang Wang: \url{yuyangw@apple.com}; Miguel Ángel Bautista: \url{mbautistamartin@apple.com}}
\date{\sffamily December 5, 2026}

\begin{document}

\maketitle

\begin{figure}[tbh!]

\centering
\begin{minipage}[t]{0.985\linewidth}
\centering
\includegraphics[width=\linewidth]{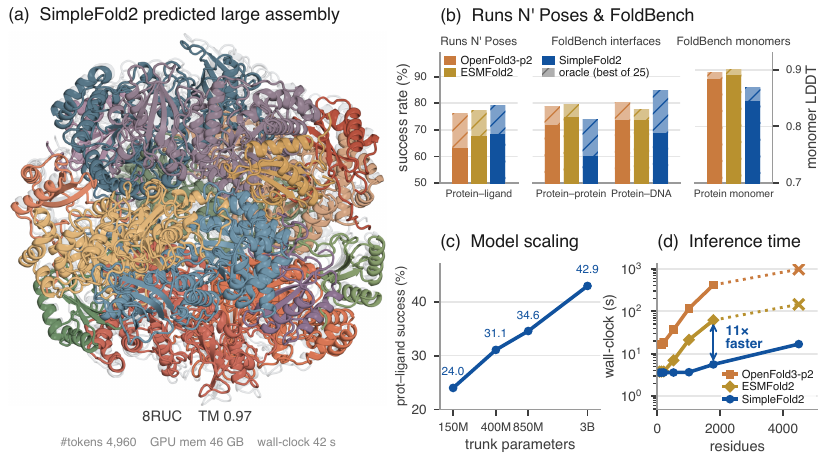}\\
\end{minipage}
\caption{(a) \ourmodel{} enables scalable prediction of large complexes with $O(10^3)$ residues on a single NVIDIA H100 GPU, which is largely intractable using AlphaFold-style architectures (8RUC, $4{,}960$ tokens: $42$\,s per sample with $600$ sampling steps and a $46$\,GB peak including the pLMs). (b) Performance of \ourmodel{},  OpenFold3-p2 and ESMFold2 across biomolecules: success rate on Runs N' Poses and on FoldBench interfaces (protein-protein and protein-DNA), and lDDT on FoldBench protein monomers. Solid bars show the sample selected by each model's confidence ranking; hatched extensions show the best of $25$ samples (oracle). (c) Scaling \ourmodel{} yields consistent performance gains on protein-ligand complexes (FoldBench success rate averaged over $25$ samples per target). (d) Wall-clock for different co-folding models on a single NVIDIA H100 GPU, over different token counts (crosses on a dotted segment denote OOM and estimated usage).}
\label{fig:intro}
\end{figure}

\section{Introduction}

Determining the 3D atomic structure of biomolecular complexes, where a protein interacts with other proteins, nucleic acids, or small-molecule ligands, is a critical challenge in frontier computational biology. Many downstream tasks in biology and drug discovery, from high-throughput screening to de novo design, are directly dependent on knowledge of the atomic structure~\citep{american2002molecular,watson2023novo,lyu2019ultra}. While experimental methods like X-ray crystallography, cryo-electron microscopy, or nuclear magnetic resonance are the gold standard \citep{berman2000pdb}, they can entail months to years of experimental effort~\citep{tunyasuvunakool2021highly}. To address this cost, several attempts have been made to train ML models on publicly available experimental data to estimate protein structures from their corresponding amino-acid sequence information. Running inference on these models is much more cost efficient than experimentally determining biomolecular structures even when taking into account training cost.

Most notably, the AlphaFold series of works \citep{jumper2021highly, abramson2024accurate} obtained strong performance on monomer and complex prediction by carefully designing both network architectures and training objectives specifically for biomolecular structure prediction. The original AlphaFold3 architecture has now been adopted in several co-folding models (both open and closed source) such as Protenix~\citep{bytedance2025protenix}, Boltz-1~\citep{wohlwend2024boltz}, Chai-1~\citep{boitreaud2024chai}, RoseTTAFold~\citep{baek2021rosettafold}, and SeedFold~\citep{zhou2025seedfold}, which differ slightly in data and training recipe but share the same overall architectural design and training objective. In particular, these AlphaFold-style architectures explicitly encode pairwise interaction tensors and process them via very deep encoders with several blocks of Pairformer layers \cite{abramson2024accurate} with \emph{triangular} updates, which encode a geometric inductive bias but scale cubically with sequence length~\citep{abramson2024accurate}.

In practical settings, these co-folding models are often deployed in larger pipelines for protein design, virtual screening, target identification, lead optimization, etc. These pipelines require running many rounds of inference (sometimes in the order of $10^5$ times) in order to select a few reasonably accurate candidate structures for downstream experimental validation. As a result, the value of co-folding models is a function of both their accuracy and their throughput. This is even more prominent in agentic workloads where agents can run co-folding models autonomously via tool calling~\citep{anthropic2026biomolecular,merchant2026high}. In typical settings this is evaluated via inference-time scaling, where models are repeatedly run under a certain computational budget, expressed either as a number of samples to be generated by a model or the total amount of wall-clock time. The ability to maximize the throughput of a co-folding model is therefore very important for real deployment scenarios (see Section~\ref{sec:exp-tts} for test-time scaling results).

In this work, we introduce \ourmodel{}. Like SimpleFold \citep{wang2026simplefold}, \ourmodel{} is based on the core hypothesis that co-folding is fundamentally a conditional generative modeling problem, not dissimilar to problems like text-to-image generation \citep{ldm} where scaling up generative models has yielded success \citep{peebles2023scalable,sd3}. While SimpleFold tackled the protein monomer case, \ourmodel{} extends to general biomolecular co-folding, which is a more complicated and challenging task. Unlike AlphaFold-style architectures, in \ourmodel{}'s structure generator every latent is a single-sequence representation, not a pairwise tensor. We do not build any bespoke architectural components~\citep{abramson2024accurate} or optimized kernels \citep{nvidia_cuequivariance} and only leverage operators that standard transformer blocks already use \citep{flashattention}. As a result, we can scale up model sizes without large memory or compute overhead. \ourmodel{}'s sampler uses $\sim 0.3 \times$ the memory of AlphaFold-style models and runs at least $\sim 10 \times$ faster for complexes around $1700$ residues, with favorable scaling behavior as the complex size increases (see Table~\ref{tab:ablations}d for memory usage of \ourmodel{} in comparison to other co-folding models). In particular, \ourmodel{}-3B folds a $4{,}960$-token complex on a single H100 in $42$\,s per sample using $46$\,GB of memory including its pLMs (Figure~\ref{fig:intro}a), while AlphaFold-style models hit memory limits (see Figure~\ref{fig:large1} for examples of \ourmodel{} predictions on large protein assemblies). Our contributions are as follows:

\begin{itemize}[leftmargin=*,itemsep=1pt,topsep=3pt]
    \item We introduce {\ourmodel}, a co-folding model built using general purpose transformers. \ourmodel{} only uses single-token representations, a training objective with only two terms, and no pair representation, triangle updates, template stacks or recycling loops in its structure generator.

    \item We scale \ourmodel{} to 3B parameters. We benchmark it in three settings -- FoldBench, OpenBind, and Runs N' Poses -- and find that scale unlocks strong protein-ligand performance and comparable monomer performance at a fraction of the memory and runtime of AlphaFold-style models.

    \item We characterize the inference-time scaling of \ourmodel{}. We find that the efficiency from using a simple architecture allows \ourmodel{} to set new Pareto boundaries in GPU time compared to success rate on complexes like protein-ligands and protein-DNAs. Ranked by its own confidence module, it stays below the strongest baseline, which makes sample ranking the main bottleneck.

\end{itemize}

\section{Background and related work}

\textbf{Diffusion and flow matching:} Diffusion and flow matching models~\citep{albergo2023stochastic, lipman2022flow, song2019generative} use a neural network to parameterize a time-dependent flow that matches a tractable prior distribution to an empirical data distribution. To generate new samples, one samples from a prior (conventionally a standard Gaussian) and integrates the time-dependent flow by repeatedly running the network. Explicitly, we define the corruption process to be an interpolant between noise $\epsilon$ and data $\mathbf{x}_1$ and train a neural network to predict the instantaneous velocity  $\mathbf{v}_\theta(\mathbf{x}_t, t) = \mathbb{E}[\mathbf{x}_1-\epsilon|\mathbf{x}_t, t]$. A common choice is the linear interpolant $\mathbf{x}_t = t\mathbf{x}_1 + (1-t)\epsilon$. Samples can be generated by integrating through the flow trajectory.

\textbf{Biomolecular co-folding:} Co-folding models like Boltz \citep{wohlwend2024boltz}, Chai \citep{boitreaud2024chai}, Protenix \citep{bytedance2025protenix} and OpenFold3 \citep{openfold3-preview}, closely follow the AlphaFold3 \citep{abramson2024accurate} network architecture (we refer to these as AlphaFold-style architectures). In these architectures, an explicit pair representation $\mathbf{z} \in \mathbb{R}^{L \times L \times c}$ is initialized using features from deep MSA stacks, and then updated via a large number of Pairformer blocks. Each Pairformer block consists of a sequence of triangular update layers (each of which scales as $O(L^3)$, where $L$ is the sequence length). After the Pairformer stack, the resulting pair representation is used to condition a lightweight diffusion transformer by biasing the attention logits. ESMFold2~\citep{candido2026language} maintains a similar structure, though the pair representation is initialized using features from a pLM pretrained on a large set of amino-acid sequences \citep{candido2026language}, optionally with an MSA, as opposed to processing a deep MSA stack \citep{abramson2024accurate}. Earlier, OmegaFold~\citep{omegafold} and ESMFold~\citep{lin2023evolutionary} showed that protein pLMs can replace MSAs for monomer folding, ESMFold by conditioning the AlphaFold2 structure module on a large pLM, and DiffDock~\citep{corso2023diffdock} framed protein-ligand docking as a generative diffusion problem. We refer readers to Tab. \ref{tab:design} for more details on key architectural differences between models and Appendix \ref{sec:app:related_work} for a deeper related work discussion.

Although \pairformer{s} and triangular update layers are powerful, they are also very expensive in both memory and compute. This has motivated recent work on hardware-aware implementations for these operations. \cite{ouyang2026triangle} replaces triangle attention by triangle multiplication, which scales similarly but is more efficient to implement. Works like cuEquivariance~\citep{nvidia_cuequivariance} and ~\cite{lin2026fold} build out optimized versions of triangle operations to reduce peak memory load across GPUs. From a methodological viewpoint, the question of whether {\pairformer}s are necessary remains open. Practically, the use of triangular updates limits both sequence length (a particular problem for multi-chain complexes) and inference scaling.

\section{\ourmodel{}}
\label{sec:method}

\begin{table}[t]
\caption{Key design comparison. \ourmodel{} discards the pair representation and every block used to process it in its structure generator,
replacing the roles it played with standard single-sequence attention blocks (\S\ref{sec:cofolding}). While ESMFold2 also uses a large frozen pLM, it employs it to \emph{initialize} a pair representation rather than
to replace it. $L$ = number of tokens. Sequence states are per-token vectors ($L \times c$); pair states are features for every pair of tokens ($L \times L \times c$), updated by triangle operations at $O(L^3)$ cost. \ourmodel{}'s structure generator keeps no pair states. Its confidence module builds its own $64$-channel pair representation from the generator's sequence states and the predicted inter-atomic distances, and updates it with four blocks of triangle multiplication. The confidence modules of AlphaFold-style models and ESMFold2 instead refine their trunk's pair states: AlphaFold-style models with four Pairformer blocks (triangle multiplication and triangle attention), and ESMFold2 with four blocks of triangle multiplication.}
\label{tab:design}
\begin{center}
\setlength{\tabcolsep}{4pt}
\renewcommand{\arraystretch}{0.94}

\footnotesize
\begin{tabular}{@{}l>{\columncolor{green!6}}lcc@{}}
\toprule
 & \textbf{\ourmodel{}} & \textbf{AlphaFold-style} & \textbf{ESMFold2}\\
\midrule
Trunk representation
  & Sequence states
  & Pair states
  & Pair states \\
Trunk sequence scaling
  & $O(L^2)$ attention
  & $O(L^3)$ triangles
  & $O(L^3)$ triangles \\
Evolutionary input
  & Shallow in-context MSA
  & Deep MSA (trunk)
  & pLM + deep MSA \\
Trunk passes per evaluation
  & One
  & Recycling
  & Recycling (10 by default) \\
Chain/symmetry identity
  & Axial RoPE
  & Pair biases
  & Pair biases \\
Chemical graph
  & Laplacian eigenvectors
  & Pair features
  & Pair features \\
Generative objective
  & Flow matching (velocity)
  & Diffusion (EDM)
  & Diffusion (EDM) \\
Training objective terms
& FM, lDDT
& DM, lDDT, dist, bond
& DM, lDDT, dist, bond \\
\bottomrule
\end{tabular}
\end{center}
\end{table}

\subsection{\ourmodel{} design space}
\label{sec:cofolding}

\begin{figure}
    \centering
    \includegraphics[width=\linewidth]{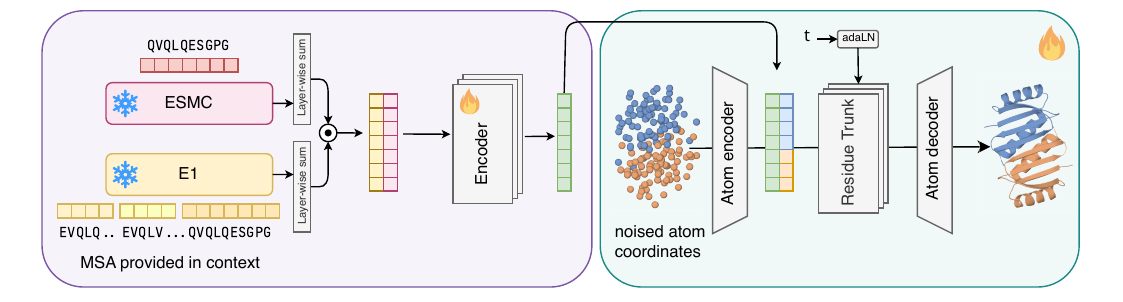}
    \caption{\textbf{\ourmodel{} architecture}. We first independently \hextext{7956A6}{\textbf{encode}} protein sequences via a learned weighted sum over hidden states from ESMC-6B and E1, where MSAs are provided in context to the latter. These features are jointly processed with other chains (e.g., ligands and nucleic acids) using a trainable encoder. To condition the \hextext{198A88}{\textbf{diffusion decoder}}, we concatenate these features in-channel with a residue-level encoding of the noised atomic coordinates. The output of the residue trunk is passed through an atom decoder to return it to atom-space.}
    \label{fig:arch}
\end{figure}

\ourmodel{} is built from standard transformer blocks with adaptive layer norm~\citep{peebles2023scalable}, QK-normalization \citep{dehghani2023scaling} and SwiGLU~\citep{shazeer2020glu}. A high level architecture diagram is shown in Figure~\ref{fig:arch}. We highlight significant design choices in Tab. \ref{tab:design} and describe them in this section, with detailed ablations in Section~\ref{sec:ablations}.

\textbf{Architecture: } Our primary departure from monomer-only SimpleFold \citep{wang2026simplefold} is to split the architecture into an encoder-decoder model (Figure~\ref{fig:arch}), where the encoder processes protein sequences (and other binders when required) and the decoder generates atomic coordinates. Both encoder and decoder are standard transformer models. The encoder is independent of $t$ and is amortized across timesteps, while the decoder is conditioned on $t$ using adaLN layers~\citep{peebles2023scalable}.

\emph{Encoder: }Similar to text-to-image models \citep{ldm, sd3}, we combine information from multiple pLMs to attain an initial embedding for our trainable encoder. In particular, we concatenate features from ESMC-6B~\citep{candido2026language} and E1-600M~\citep{jain2025e1} across the channel dimension before being consumed by our encoder. E1-600M~\citep{jain2025e1} allows us to integrate MSA information in-context, providing an efficient and simple way to encode evolutionary information. Different from text-to-image, we incorporate the encoder output with in-channel concatenation instead of cross-attention. This is both more compute-efficient than cross-attention and provides better-aligned locality information through conditioning.

\emph{Decoder: } The flow matching decoder consumes noisy atomic coordinates $\mathbf{x}_t$ by Fourier-embedding the coordinates~\citep{tancik2020fourier} (along with element, charge, and atom information). An atom encoder projects atomic features and groups them at the residue level tokens. These grouped tokens are concatenated with the encoder output and fed to a deep residue trunk. Finally an atom decoder ungroups and projects residue tokens to be decoded into atomic coordinates.

\textbf{Featurization: } AlphaFold3-style models encode chain and symmetry IDs using pairwise biases. We instead encode chain and symmetry IDs using axial rotary embeddings~\citep{su2024roformer}, where we rotate channels using the features $(\texttt{residue\_index}, \texttt{entity\_id}, \texttt{asym\_id}, \texttt{sym\_id})$. This provides relative information (e.g., are these residues from the same chain?) without requiring absolute positional embeddings.

\emph{Ligands: }AlphaFold3 encodes ligands using pairwise distances from a reference conformer. To generate invariant per-token representations, we instead eigendecompose the bond-graph Laplacian and use the $k$ lowest eigenvectors to featurize ligand connectivity \citep{wang2023swallowing}.

\textbf{Objective: }We train \ourmodel{} using a combination of two objectives: a flow-matching objective and a smooth lDDT term. The former regresses the target velocity over heavy atoms with two co-folding-specific modifications relative to SimpleFold \citep{wang2026simplefold}.
\begin{equation}
\ell_\mathrm{FM} = \mathbb{E}_{\mathbf{x}, \mathbf{c}, \boldsymbol{\epsilon}, t}
\left[\frac{w(t)}{N_a}\big\|\mathbf{v}_\theta(\mathbf{x}_t, \mathbf{c}, t) - \mathbf{v}_t^{\star}\big\|^2\right],
\qquad w(t) = t^2 + (1-t)^2,
\label{eq:fm}
\end{equation}
First, the timestep weight $w(t)$ normalizes the expected velocity-MSE to $O(1)$ at every noise level; without it the noisy end of the path dominates the gradient. Second, the regression target $\mathbf{v}_t^\star$ is taken against a \emph{weighted-Kabsch-aligned} ground truth: we form the one-step estimate $\hat{\mathbf{x}}(\mathbf{x}_t) = \mathbf{x}_t + (1-t)\mathbf{v}_\theta$, align $\mathbf{x}$ onto it, and regress toward the aligned target. This removes the global rigid-motion component of the error. In addition, we include a smooth lDDT term on the same one-step estimate to capture fine-grained local geometry.

\begin{equation}
\ell_\mathrm{lDDT} = \mathbb{E}\left[1 - \frac{\sum_{i \neq j}\mathbbm{1}(\delta_{ij} < \mathcal{C}_{ij})\,\sigma(|\delta_{ij} - \hat{\delta}_{ij}|)}{\sum_{i \neq j} \mathbbm{1}(\delta_{ij} < \mathcal{C}_{ij})}\right],
\label{eq:lddt}
\end{equation}

where $\delta_{ij}$ and $\hat{\delta}_{ij}$ are ground-truth and predicted inter-atomic distances and $\sigma(\cdot)$ averages four sigmoids at thresholds $\{0.5, 1, 2, 4\}$\,\AA{}. The neighbor cutoff $\mathcal{C}_{ij}$ is modality-dependent---$30$\,\AA{} for nucleic-acid pairs against $15$\,\AA{} elsewhere---since nucleic acids are locally sparser than protein cores. The total objective is $\ell = \ell_\mathrm{FM} + \ell_\mathrm{lDDT}$.

\textbf{Self-conditioning.} At each step the model is shown its own estimate of the clean structure, i.e., $\hat{\mathbf{x}} = \mathbf{x}_t + (1-t)\,\mathbf{v}_\theta(\mathbf{x}_t, t)$~\citep{chen2022analog}. We only keep to one coordinate per token by taking the token's representative atom, embed that coordinate with the same Fourier encoding the model uses for positions, and concatenate it to the token latent entering the flow trunk. During training the estimate comes from an extra forward pass run under \texttt{no\_grad} and detached; self-condition is applied on $90\%$ of training steps and replaced by the unconditioned null input on the remainder $10\%$. At inference self-condition is applied for free: the denoised output of one integration step is the estimate fed to the next, and only the first step uses the null input.

\textbf{Timestep sampling.} Training timesteps are drawn from a mixed logit-normal and uniform distribution, $t \leftarrow 0.98\, \mathtt{LN}(m, s^2) + 0.02\,\mathcal{U}(0,1)$, with $m = 1.2$, $s = 1.5$. This shifts the timesteps in training toward clean data (close to $t=1$), concentrating capacity on the low-noise end of the trajectory where fine atomic detail is resolved.

\textbf{Inference.} At inference we take the variance-exploding EDM schedule in AlphaFold3 and drive it with our velocity field. See Appendix~\ref{sec:app:ablations} for details on our sampler ablations and exact configuration.

\textbf{Confidence Module: } The confidence module architecture is similar to \cite{abramson2024accurate}, where it reads both latents from encoding-trunk and flow-trunk at $t=1$ as well as a binned distance embedding of the predicted coordinates. Since \ourmodel{} has no pair track, the confidence module builds its own as a rank-$64$ outer sum. Four blocks alternate pair-biased self-attention with a triangle multiplicative update on that pair representation, and emit pAE, pDE, per-atom pLDDT, a resolved mask, and an auxiliary distogram supplying the contact probabilities the global pDE needs. It is worth noting that the architecture and training process of the confidence module is not the main focus of this work and might be a suboptimal model. In Appendix~\ref{app:tts-extra} we analyze different choices of confidence modules.

\section{Experiments}
\label{sec:exp}

\subsection{Setup}
\label{sec:exp-setup}

\textbf{Models.} Our largest model \ourmodel{}-3B uses hidden size $2048$, a $20$-block encoding trunk, a $28$-block flow trunk, and $2$- and $6$-block atom encoder and decoder respectively. Detailed model configurations can be found in Appendix~\ref{sec:app:model-configs}.

\textbf{Training and inference: } \ourmodel{} is trained with a hybrid optimizer: We use Muon \citep{jordan2024muon} on two-dimensional weights and AdamW \citep{kingma2017adam} at half the learning rate on every remaining parameter. The full training contains three training phases. In the first training phase of \ourmodel{}-3B, the model is trained for 150k iterations with crop size $C=384$ and each crop replicated into $N_c=48$ copies at different noise levels. We use $N_p=64$ B200 GPUs and $n_\mathrm{msa} = 8$. We use a learning rate of $0.0004$ for Muon with a $2.5$k linear warmup. The second phase trains the model for 20k iterations with $C=640$ and $N_c=20$ while the third phase continues the training for another 40k iterations with $C=768$ and $N_c=16$. In the third training phase, we apply a cosine LR decay to $1\%$ of the original learning rate peak. We also apply EMA=0.999 during training.
Our confidence module training is conducted at a separate training phase using a frozen (i.e. pretrained) \ourmodel{}-3B model on structures from rollouts of $25$ steps.
During inference, unless stated otherwise, we use $200$ sampling steps and follow the $5 \times 5$ protocol where 5 seeds are drawn and 5 samples are generated per seed. \ourmodel{} is evaluated at its training MSA depth ($n_\mathrm{msa} = 8$). For each metric, we report the ranked performance over $25$ samples and the \emph{oracle} best-of-$25$ performance.

\textbf{Data.} We train on a mixture of experimental structures from the PDB~\citep{berman2000pdb} and distilled data used in OpenFold3 \citep{openfold3-preview}, sampled per batch with fixed probabilities.
In all three training phases, we apply the ratio of 74\%/1\%/12.5\%/12.5\% for distilled long-monomers/distilled short-monomers/PDB structures/PDB interfaces and apply both spatial and sequential cropping, with crop sizes of $384$, $640$ and $768$ tokens in the three phases.
We follow exactly the same PDB data cutoff as main co-folding models like AlphaFold3, OpenFold3, ESMFold2. Namely only PDB structures released before September 30, 2021 are included in training data, which makes the results comparable to other baseline models.

\textbf{Baselines:} We benchmark our performance against AlphaFold3 \citep{abramson2024accurate} and OpenFold3-p2~\citep{openfold3-preview}, an open source AlphaFold reproduction. We also include ESMFold2~\citep{candido2026language} in both single sequence and MSA modes. Finally we also compare with a full suite of AlphaFold-style models, including Boltz \citep{wohlwend2024boltz}, Protenix \citep{bytedance2025protenix}, and Chai \citep{boitreaud2024chai}. We compare our \ourmodel{} with co-folding baseline models on multiple benchmarks. For FoldBench and OpenBind we use the official target sets. For Runs N' Poses we start from the benchmark's common subset on which AlphaFold3, Protenix, Chai-1 and Boltz-1 all have valid scores, and keep the systems of OpenFold3-p2's main comparison. After removing the pairs that could not be scored for every model, we get $1{,}735$ pairs in $1{,}541$ systems, on which all models are compared using the benchmark's official SuCOS-pocket similarity bins. Appendix~\ref{sec:app:baselines} lists the source of every baseline number.

\subsection{Runs N' Poses}
\label{sec:exp-rnp}

\begin{figure}[t]
\centering
\begin{minipage}[t]{0.98\linewidth}
\centering
\includegraphics[width=\linewidth]{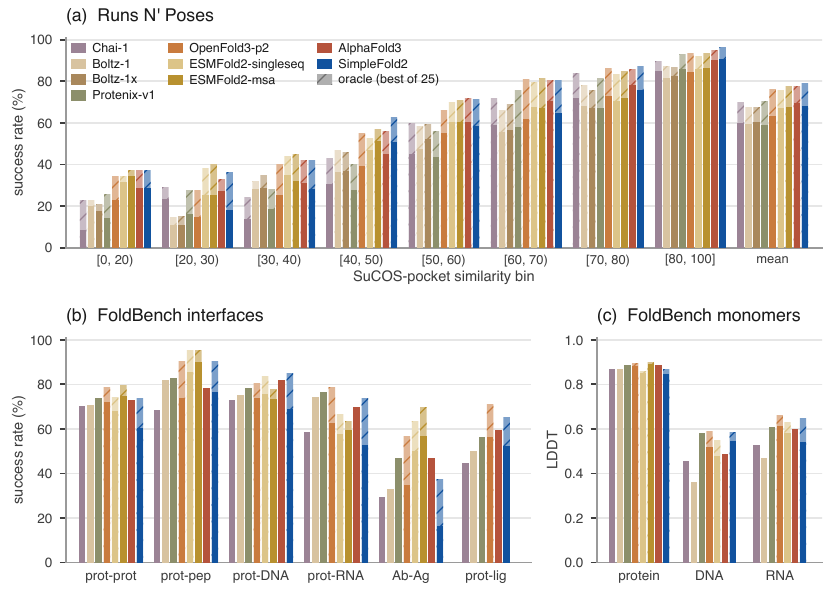}\\
\end{minipage}
\caption{Results of \ourmodel{} compared with co-folding baseline models.
\textbf{(a)}~Runs N' Poses success rate (lDDT-PLI $>0.8$ and RMSD $<2$\,\AA) as a function of SuCOS-pocket similarity to the training set, with the mean pooled over all $1{,}735$ ligand instances at right. \textbf{(b)}~FoldBench interface success rate (DockQ $\ge 0.23$; protein--ligand instead requires RMSD $<2$\,\AA{} and lDDT-PLI $>0.8$).
\textbf{(c)}~FoldBench monomer mean lDDT.}
\label{fig:rnp_foldbench}
\end{figure}

Runs N' Poses (RnP) ~\citep{vskrinjar2025have} is a protein-ligand co-folding benchmark in which data is stratified by the SuCOS-pocket similarity of the binding site to the training set. This provides a way to measure how models generalize to pockets beyond the training data. In RnP, a prediction is successful when lDDT-PLI $>0.8$ and RMSD $<2$\,\AA. We evaluate on the $1{,}735$ ligand instances across $1{,}541$ systems described in Section~\ref{sec:exp-setup}, drawing $5$ flow-matching samples from $5$ seeds per target and selecting based on the model's own confidence score (Figure~\ref{fig:rnp_foldbench}a). In particular, we adapt ligand--protein chain-pair ipTM to rank samples from \ourmodel{}.

\begin{wrapfigure}{r}{0.26\textwidth}
\vspace{-1.\intextsep}
  \centering
  \includegraphics[width=\linewidth]{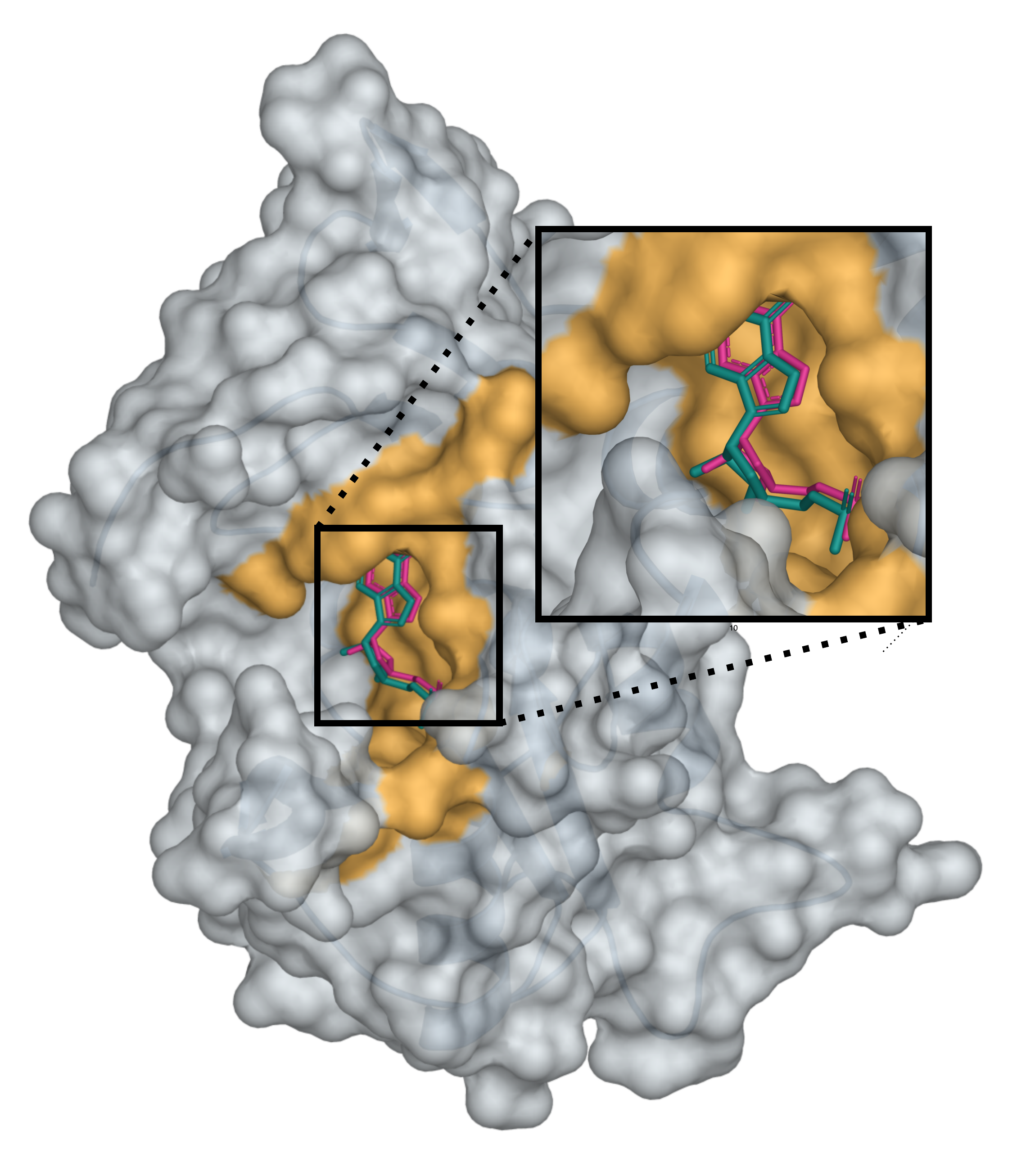}
  \caption{\small Structure \texttt{8fx3} from RnP. Our \textcolor{sf2teal}{\textbf{\ourmodel{} prediction}} closely matches the \textcolor{gtmagenta}{\textbf{ground truth pose.}}}
  \label{fig:example_rnp}
  \vspace{-2.5\intextsep}
\end{wrapfigure}

On ranked performance across the whole dataset, \ourmodel{} attains a $68.3\%$ success rate, slightly improving on ESMFold2 by $0.6\%$. \ourmodel{} clearly outperforms most existing co-folding models like OpenFold3-p2, Boltz-1x, Chai-1, Boltz-1 and Protenix-v1 by a margin ranging $5.0$\% to $9.2$\%. \ourmodel{} only underperforms AlphaFold3 by short gap of $1.4\%$. On oracle performance over $25$ samples (5 samples by 5 seeds) per target, \ourmodel{} scores $79.1\%$, the highest of all models, against $77.7\%$ for AlphaFold3, $77.4\%$ for ESMFold2, $76.2\%$ for OpenFold3-p2 and $67$-$71\%$ for the rest of models. \ourmodel{} thus generates protein-ligand poses of higher quality than all other co-folding models. Figure~\ref{fig:example_rnp} shows a docked sample.

A natural expectation is that \ourmodel{} would perform poorly on low similarity bins since it does not encode the inductive biases in AlphaFold3-style architectures. In Figure~\ref{fig:rnp_foldbench}a we find that for high similarity bins \ourmodel{} attains the highest success rate of any model in the $[80,100]$ bin, $90.9\%$ against $90.3\%$ for AlphaFold3, and $75.7\%$ in $[70,80]$. More surprisingly, we also find that on the $372$ instances in the four lowest-similarity bins (the regime in which pocket novelty is greatest and most models degrade sharply) \ourmodel{} attains $37.6\%$ SR. This result is better than or competitive with every other model: it is on par with AlphaFold3 ($37.1\%$) and ESMFold2 ($40.6\%$), and well ahead of OpenFold3-p2, Boltz, Chai-1 and Protenix-v1 by $7.5$ to $15.3$ points. To our knowledge, this is the first empirical result of its kind, demonstrating the generalization capabilities of general purpose transformer architectures for co-folding.

\subsection{FoldBench}
\label{sec:exp-foldbench}

FoldBench~\citep{xu2025benchmarking} evaluates monomer folding and assembly co-folding on a low-homology set spanning nine categories: protein, DNA, and RNA monomers (scored by mean lDDT) and protein-protein, protein-peptide, protein-DNA, protein-RNA, antibody-antigen, and protein-ligand interfaces, scored by success rate (i.e., DockQ $\ge 0.23$ or RMSD $<2$\,\AA{} and lDDT-PLI $>0.8$ for protein-ligand). Each model ranks its own samples with its own confidence outputs. For \ourmodel{}, FoldBench interfaces use the ranking score $0.8\,\mathrm{ipTM} + 0.2\,\mathrm{pTM}$, protein--ligand uses $-$ipDE, and monomers use pLDDT. On monomers \ourmodel{} is competitive across all three modalities (Fig.~\ref{fig:rnp_foldbench}(c)). On protein monomers, \ourmodel{} attains a $0.84$ lDDT, comparable to other baseline models. \ourmodel{} is the second best DNA model at a mean lDDT of $0.547$, ahead of models including AlphaFold3 and OpenFold3-p2. On RNA it obtains an lDDT of $0.543$, slightly ahead of Chai-1 and ahead of Boltz-1.

\begin{figure}[!htbp]
\centering
\includegraphics[width=\linewidth]{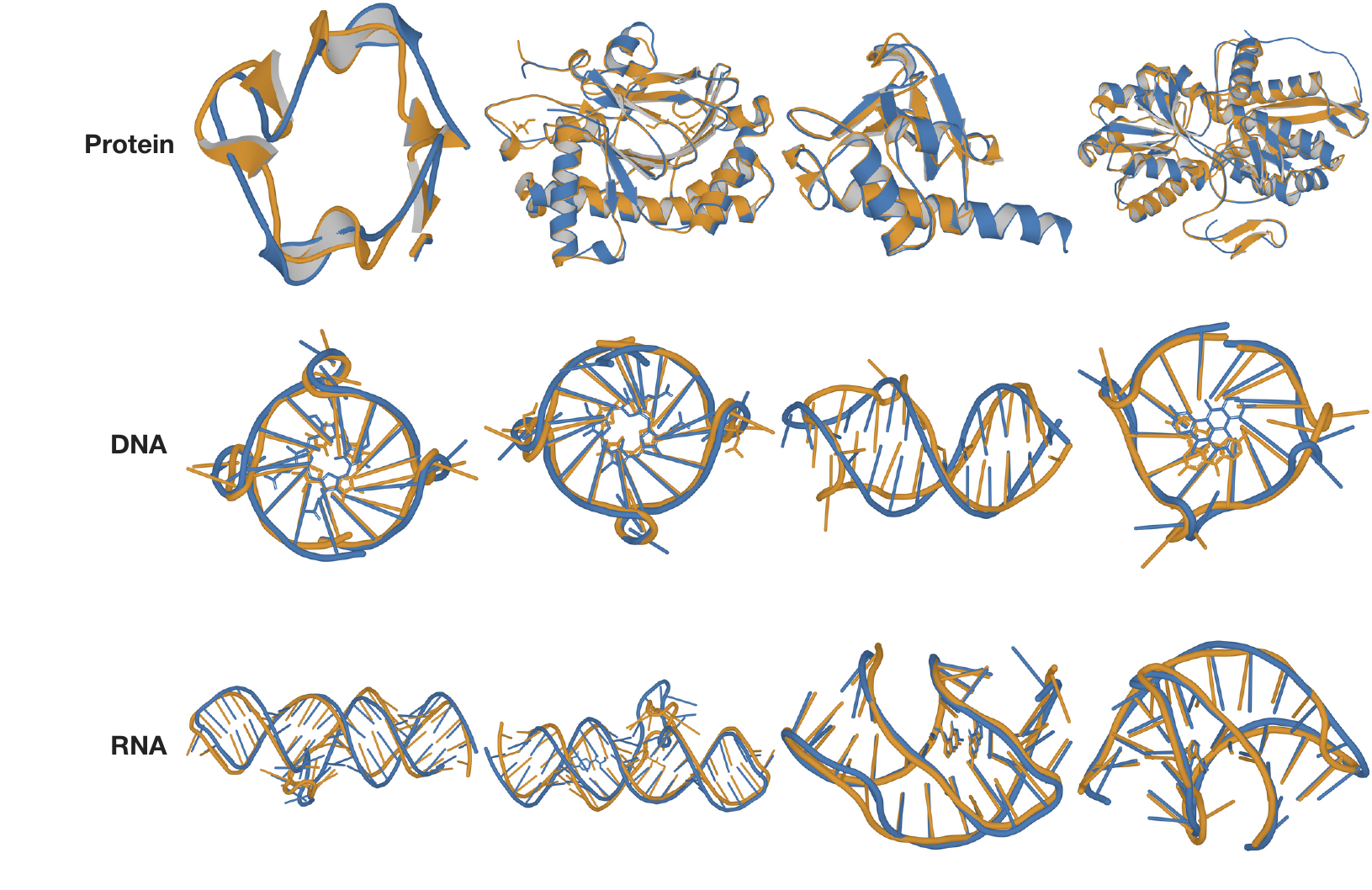}
\caption{\textbf{Structure overlays} between \textcolor{sf2blue}{\textbf{predicted}} and \textcolor{sf2amber}{\textbf{ground truth}} across protein, RNA, and DNA monomers.}
\label{fig:monomer-overlays}
\end{figure}

\begin{figure}[!htbp]
\centering
\includegraphics[width=\linewidth,height=0.82\textheight,keepaspectratio]{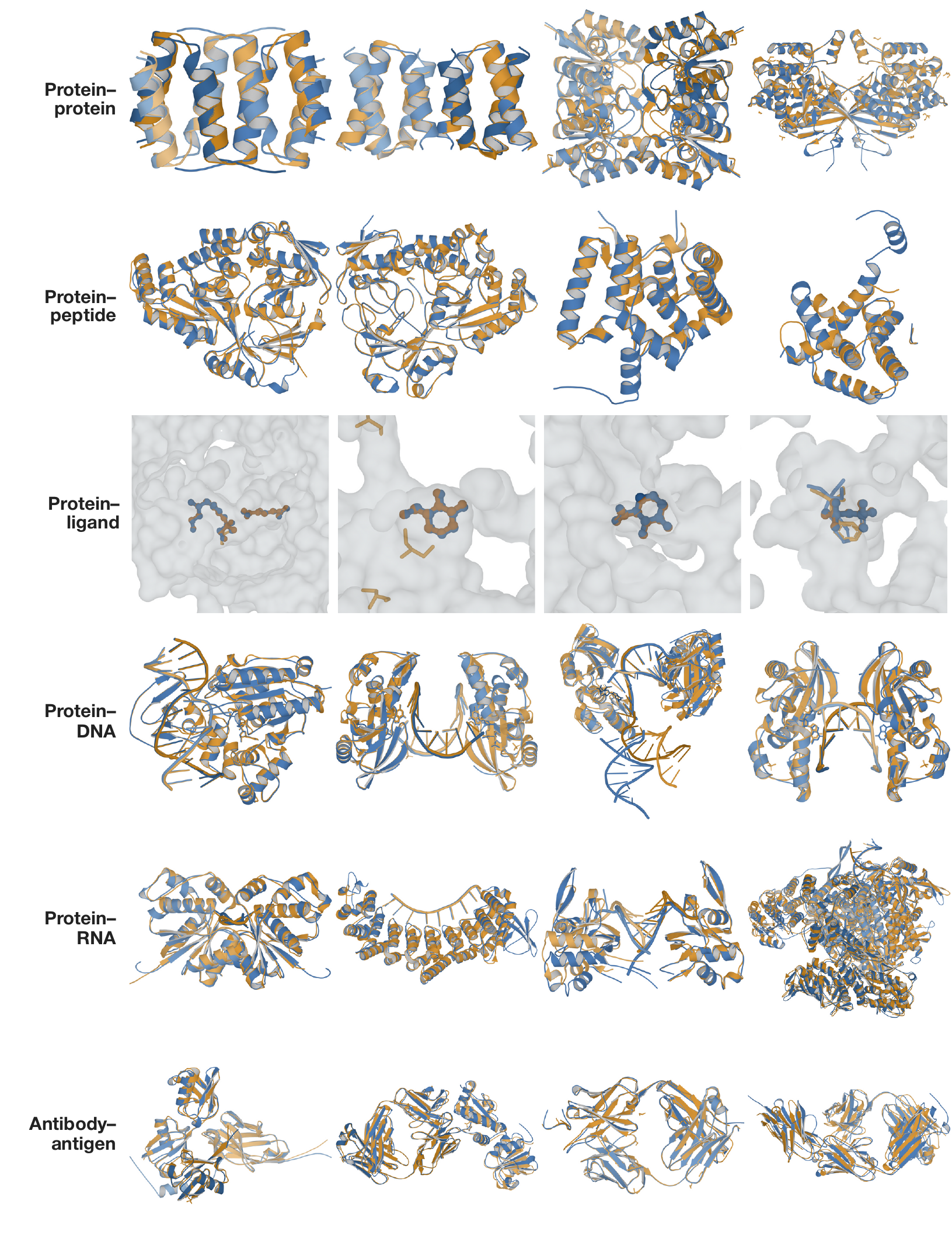}
\caption{\textbf{Structure overlays} between \textcolor{sf2blue}{\textbf{predicted}} and \textcolor{sf2amber}{\textbf{ground truth}} interacting complexes.}
\label{fig:interaction-overlays}
\end{figure}

On interfaces, \ourmodel{} shows comparable performance on  several co-folding categories including protein-ligand, protein-DNA, and protein-peptide (Fig.~\ref{fig:rnp_foldbench}b). In particular, \ourmodel{} achieves $52.2\%$ success rate on protein-ligand, ahead of Boltz-1 ($50.0\%$) and Chai-1 ($44.9\%$); on protein-peptide $76.5\%$, ahead of OpenFold3-p2 ($73.8\%$); and on protein--DNA $68.9\%$, close to ESMFold2-MSA and OpenFold3-p2 (both $73.7\%$). When analyzing oracle performance over the pool of $25$ generated structures \ourmodel{} reaches $65.3\%$ on protein-ligand; $90.2\%$ on protein-peptide, matching the oracle performance of OpenFold3-p2. Two categories worth further analysis are antibody-antigen and protein-RNA, for which \ourmodel{} lags behind existing models. Since all models are trained on the same PDB, data scarcity alone does not explain this gap. We hypothesize that the structural priors of AlphaFold-style architectures, most notably pair representations updated by triangle operations, help most where training examples are few. \ourmodel{} removes most of these priors from its generator and has to learn this geometry from data, so it is competitive where data are plentiful, as for protein monomers and protein-ligand complexes (see Sect.~\ref{sec:exp-rnp}), and falls behind where they are scarce. We strongly believe that collecting synthetic training sets of antibody-antigen structures, (similar to TorchCraft~\citep{team2026torchcraft}) will close this gap. We show visualizations of predicted structures and complexes in Figures~\ref{fig:monomer-overlays} and~\ref{fig:interaction-overlays}.

\subsection{OpenBind}
\label{sec:exp-openbind}

\begin{figure}[t]
\centering
\begin{minipage}[t]{0.98\linewidth}
\centering
\includegraphics[width=\linewidth]{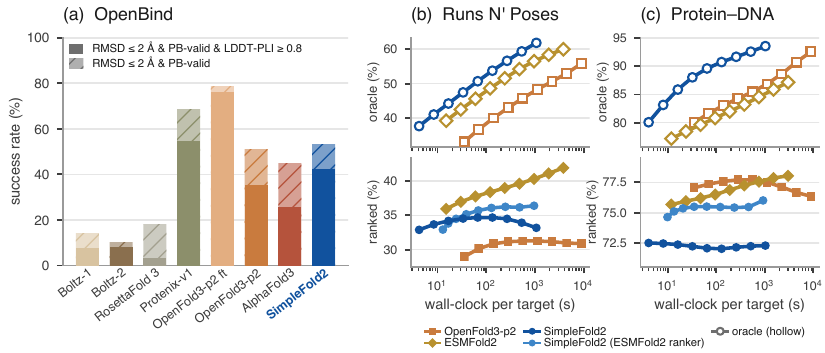}\\
\end{minipage}
\caption{
(a)~Results of \ourmodel{} on OpenBind (top-$25$ success; solid: RMSD $\le 2$\,\AA{}, PB-valid and lDDT-PLI $\ge 0.8$; hatched: RMSD $\le 2$\,\AA{} and PB-valid; \ourmodel{} is sampled with step scale $\eta=1.0$ on OpenBind and $1.5$ elsewhere). Inference-time scaling: success rate as a function of runtime on (b) Runs N' Poses targets with pocket similarity below $40$ and (c) FoldBench protein--DNA. Each curve shows the success rate as the number of independent seeds is increased, plotted against the resulting single-card GPU-seconds per target including ranking (log scale); the top row shows the oracle (best sample, hollow markers) and the bottom row the confidence-ranked sample (filled markers), using each model's own ranker and, for \ourmodel{}, also the ESMFold2 ranker. }
\label{fig:openbind_tts}
\end{figure}

OpenBind \citep{nelen2026first} scores $802$ protein-ligand systems under a criterion stricter than pure geometric accuracy. In OpenBind a prediction counts as \emph{success-valid} only if it places the ligand within $2$\,\AA{} RMSD \emph{and} attains lDDT-PLI $\ge 0.8$ \emph{and} clears PoseBusters \citep{buttenschoen2024posebusters} validity, which takes into account both chemical and physical implausibility. Fig.~\ref{fig:openbind_tts}(a) shows the performance of \ourmodel{} compared to other co-folding models, where solid band reports the \emph{success-valid} rate, and the shaded band is the relaxation to RMSD $\le 2$\,\AA{} and PB-valid. \ourmodel{} obtains $42.1\%$ success-valid rate, ahead of OpenFold3-p2 ($35.5\%$) and AlphaFold3 ($25.8\%$), with Boltz-2, Boltz-1 and RoseTTAFold3 an order of magnitude behind. \ourmodel{} is only outperformed by Protenix-v1 and a modality specific fine-tuned version of OpenFold3-p2.

\subsection{Inference Time Scaling}
\label{sec:exp-tts}

The throughput of a co-folding model, measured as the number of structures it can generate per unit of time, is a very important metric, particularly as these models are embedded in real world pipelines like virtual screens over compound libraries. To empirically analyze this we measure inference-time scaling as oracle and confidence-ranked success rates against single-card GPU-seconds per target (on an NVIDIA H100 GPU). In these experiments \ourmodel{} uses $100$ sampling steps instead of the default $200$, and we follow the common protocol where five samples are generated per seed, i.e., one encoding-trunk pass together with the five diffusion/flow-matching samples that share its MSA draw and trunk latent. We follow the configurations provided by official ESMFold2 and OpenFold3-p2 repositories which are listed in Appendix~\ref{sec:tts-config}.

We benchmark the inference-time scaling on the hardest targets in Runs N' Poses (those with SuCOS-pocket similarity smaller than $40$) and on protein-DNA targets in FoldBench (Fig.~\ref{fig:openbind_tts}b and c); results on FoldBench antibody-antigen and protein-protein targets are in Appendix~\ref{app:tts-extra} (Fig.~\ref{fig:tts-extra}). On Runs N' Poses, running one \ourmodel{} seed takes on average $4.2$ GPU-seconds including its confidence module versus $35.2$ for OpenFold3-p2 and $15.0$ for ESMFold2 (note that we adapt ESMFold2 with its fused Triton kernel to accelerate its inference). On FoldBench protein-protein targets (Fig.~\ref{fig:tts-extra}b) \ourmodel{} takes $4.4$ GPU-seconds on average versus $43.1$ for OpenFold3-p2 and $14.6$ for ESMFold2. These times are measured on one H100 with each model at its default configuration (bf16 with compilation for \ourmodel{}, fp32 for OpenFold3-p2, and bf16 with fused kernels for ESMFold2); they include the pLMs and exclude MSA search. At matched precision, \ourmodel{} is $1.3$--$1.6\times$ faster per seed than OpenFold3-p2 (both in fp32 without compilation) and $3$--$4.5\times$ faster than ESMFold2 (both in bf16, with \ourmodel{}'s confidence module included). Appendix~\ref{sec:app:cost} breaks the cost down by component.

With oracle selection, \ourmodel{} outperforms both baselines at every GPU-time budget on Runs N' Poses (Fig.~\ref{fig:openbind_tts}b, top). It reaches $50.2\%$ at one GPU-minute per target, against $36.0\%$ for OpenFold3-p2 and $45.6\%$ for ESMFold2, and it matches OpenFold3-p2's best result after $256$ seeds ($55.8\%$ in $9{,}005$\,s) in about $220$\,s and ESMFold2's best ($59.9\%$ in $3{,}840$\,s) in about $640$\,s. The same holds on protein-DNA, where \ourmodel{} matches OpenFold3-p2's best ($92.6\%$ in $8{,}889$\,s) in about $500$\,s (Fig.~\ref{fig:openbind_tts}c, top). On protein-protein its oracle curve is comparable with OpenFold3-p2's and below ESMFold2's at every budget (Fig.~\ref{fig:tts-extra}b, top).

We also report confidence-ranked success (Fig.~\ref{fig:openbind_tts}b and c, bottom). In this setting, each model ranks its own samples with its own confidence outputs. Ranked by its own confidence module, \ourmodel{} outperforms OpenFold3-p2 on Runs N' Poses ($33.2\%$ vs.\ $30.9\%$ at $256$ seeds) but is below ESMFold2 performance, and it is below both baselines on protein-protein (Fig.~\ref{fig:tts-extra}b, bottom). Because a confidence head only needs final coordinates, we also rank the same \ourmodel{} generated structures with the confidence head of ESMFold2: we run the ESMFold2 trunk once per target and then score each sample with its confidence head, applying ESMFold2's own selection rule. This raises \ourmodel{}'s ranked success at $256$ seeds from $33.2\%$ to $36.4\%$ on Runs N' Poses and from $72.3\%$ to $76.0\%$ on protein-DNA. The strong oracle performance of \ourmodel{} is the true measure of its capability and we believe that the difference in oracle vs ranked performance for \ourmodel{} is mostly due to a suboptimal choice of  architecture and training pipeline for the confidence module. Designing and training strong confidence modules is an important follow up work for SimpleFold-style architectures which is left for future work (Appendix~\ref{app:tts-extra}).

\subsection{Training on PDB data only}\label{sec:pdbonly}
\begin{wrapfigure}{r}{0.5\textwidth}
\centering
\vspace{-1em}
\includegraphics[width=\linewidth]{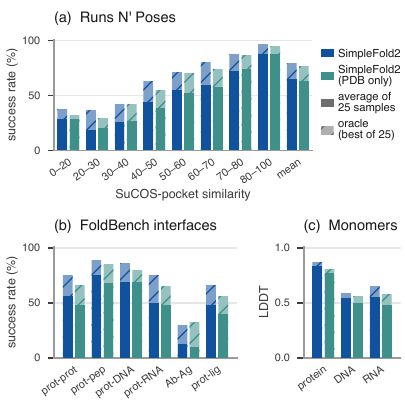}
\caption{\ourmodel{} trained on PDB data only compared with \ourmodel{}. Solid bars show the average over $25$ samples; hatched extensions show the best of $25$ samples (oracle). \textbf{(a)}~Runs N' Poses success rate. \textbf{(b)}~FoldBench interface success rate. \textbf{(c)}~FoldBench monomer lDDT. Both models use the same sampler and evaluation protocol.}
\label{fig:pdbonly}
\end{wrapfigure}

All modern co-folding models we compare against are trained on a mixture of experimental and distilled structures, which raises the question of whether general purpose architectures such as \ourmodel{} work mainly because they distill the predictions and inductive biases of AlphaFold-style models through distilled data. To test this, we train a \ourmodel{}-3B model only on experimental PDB structures and compare it with \ourmodel{} under the same evaluation protocol (Fig.~\ref{fig:pdbonly}). Trained on PDB data alone, \ourmodel{} still obtains strong results: averaged over $25$ samples, it reaches $63.6\%$ success on Runs N' Poses against $64.6\%$ for the full model and is similarly close on protein--nucleic acid interfaces, so distilled data is not essential to its performance. Distilled data instead helps \ourmodel{} scale, with the largest gains on monomers (protein lDDT $0.834$ vs.\ $0.770$) and on protein--protein and protein--ligand interfaces in FoldBench, where it adds coverage beyond the limited experimental data. These results show that the strength of \ourmodel{} comes from its general purpose architecture rather than from distilling  predictions from AlphaFold-style models: experimental data alone already yields a strong co-folding model, and distilled data is a way to boost it further.

\subsection{Ablations}
\label{sec:ablations}

We investigated a sequence of design choices for \ourmodel{}. We discuss two choices below: the choice of sequence encoder and the method of conditioning; the use of distilled data is studied separately in Section~\ref{sec:pdbonly}. We enumerate findings in Table~\ref{tab:ablations} and present further ablations and detailed results in Appendix~\ref{sec:app:ablations}. All ablations in Table~\ref{tab:ablations} use 400M models.

\textbf{Choice of pLM embedder: } A standard choice in the text-to-image setting is to combine information from multiple pLMs (commonly CLIP \citep{radford2021clip} and a T5 embedder \citep{longt5}) to generate a text encoding for an image diffusion model. Combining different models can capture complementary information, depending on their data and training objective. We consider two models: ESMC \citep{candido2026language}, the pLM that forms the base for ESMFold2, and E1 \citep{jain2025e1}, a pLM that explicitly conditions on homologous sequences using in-context learning. Both models are trained similarly using self-supervised objectives on large sequence corpuses. Table~\ref{tab:ablations}a shows that fusing the models together (via in-channel concatenation, followed by a linear projection) outperforms either model individually.

\begin{table*}[t]
\centering
\scriptsize
\setlength{\tabcolsep}{3pt}
\begin{minipage}[c]{0.41\linewidth}
\centering
\setlength{\tabcolsep}{2pt}
\begin{tabular}{@{}lrrr@{}}
\toprule
Encoder & \shortstack{Monomer\\lDDT} & \shortstack{Prot/prot\\SR (\%)} & \shortstack{Ligand\\SR (\%)} \\
\midrule
E1-600M (MSA) & 0.760 & 36.9 & 24.0 \\
ESMC-6B       & 0.760 & 29.8 & 27.0 \\
\rowcolor{gray!12}
Fused & \textbf{0.787} & \textbf{43.9} & \textbf{29.9} \\
\bottomrule
\end{tabular}\\[2pt]
(a) Sequence encoder\\[6pt]
\begin{tabular}{@{}lrrr@{}}
\toprule
Conditioning & \shortstack{Monomer\\lDDT} & \shortstack{Prot/prot\\SR (\%)} & \shortstack{Ligand\\SR (\%)} \\
\midrule
Pair bias & 0.781 & 40.2 & 25.0 \\
\rowcolor{gray!12}
Concat & \textbf{0.787} & \textbf{43.9} & \textbf{29.9} \\
\bottomrule
\end{tabular}\\[2pt]
(b) Conditioning
\end{minipage}\hfill%
\begin{minipage}[c]{0.575\linewidth}
\centering
\includegraphics[width=\linewidth]{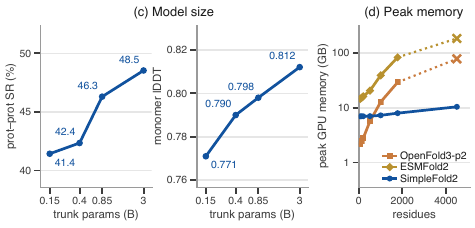}
\end{minipage}
\caption[Ablation study, model scaling and peak memory]{\textbf{Ablation study, model scaling and peak memory:} (a) Sequence encoder: fusing E1 and ESMC improves monomer lDDT, protein--protein success and protein--ligand success over either encoder alone. (b) Conditioning: in-channel concatenation outperforms pair biasing across metrics. (a) and (b) use best-of-one evaluation on FoldBench with 400M models; default configurations are {highlighted in gray}. (c) Model size: protein--protein success and monomer lDDT rise with model size, comparing four sizes ($155$M to $3.3$B parameters) trained with one recipe for $70$k steps and averaged over $25$ samples per target on FoldBench. (d) Peak memory: peak GPU memory of OpenFold3-p2, ESMFold2 and \ourmodel{} for one inference on a single H100 GPU against the number of residues; crosses on a dotted segment denote OOM and estimated usage. More detailed results in Appendix~\ref{sec:app:ablations}; training compute of each size in Appendix~\ref{sec:app:train-compute}.}
\label{tab:ablations}
\end{table*}

\textbf{Conditioning pathway: } The pair representation in AlphaFold-style architectures is updated using a sequence of expensive triangular operations, and it is projected to bias the attention logits in the diffusion decoder. We can decouple these operations; we explore conditioning the diffusion model by biasing the attention logits, but with a pair representation updated by a standard transformer (as opposed to triangular multiplication/attention). The details of this architecture are in Appendix~\ref{sec:app:ablations}. Table~\ref{tab:ablations}b shows that in-channel conditioning, in addition to being more memory efficient, generally outperforms pair-biasing without triangular operations.

\textbf{Scaling model size.} We train four sizes: $155$M, $411$M, $856$M and $3.3$B \#param, under one recipe and compare them at $70$k training steps (the 3B model with twice the batch size; Appendix~\ref{sec:app:train-compute} gives the training compute of each size). Accuracy rises monotonically with model size on protein--ligand (Figure~\ref{fig:intro}c), protein--protein and monomers (Table~\ref{tab:ablations}c). Critically, we can scale up \ourmodel{} without hitting the compute and memory limitations of AlphaFold-style architectures while also improving throughput.

\section{Conclusion}
\label{sec:conclusion}

In this work, we introduced \ourmodel{}, a biomolecular co-folding model built using standard transformer blocks and single-token representations. \ourmodel{} departs significantly from standard AlphaFold architectures and provides much more efficient performance. Because of its efficiency in both runtime and memory, it provides a compelling approach for high throughput pipelines, folding large complexes, and other critical challenges in real world biological discovery. Although \ourmodel{} underperforms the AlphaFold-style models in categories where data is particularly sparse like antibody-antigen interactions, where their structural priors likely help most, we believe that using synthetic training data will close this gap. Surprisingly, \ourmodel{} outperforms most AlphaFold-style models on co-folding protein-ligands, and is competitive across monomers. We hope our work encourages further research into how the paradigms of simplicity and scalability can be best used in frontier bioengineering.

\section*{Acknowledgments}
The authors thank Navdeep Jaitly, Tianrong Chen, Ruixiang Zhang, Dan Busbridge, Achleshwar Luthra, Weihao Liu, David Grangier, Ronan Collobert, Angelos Katharopoulos, Huangjie Zheng, and Jiatao Gu for helpful discussions.

\bibliographystyle{iclr2027_conference}
\bibliography{biblio}

\clearpage
\beginappendix
\section{Related work}
\label{sec:app:related_work}
\textbf{Biomolecular cofolding: }The seminal work in protein folding was AlphaFold2~\citep{jumper2021highly}, which achieved unprecedented accuracy in monomer structure prediction by parameterizing atomic structure as a set of rigid-body frames (rotations and translations). AlphaFold-Multimer~\citep{evans2021protein} expanded the AlphaFold2 approach to fold complexes. RoseTTAFold All-Atom~\citep{krishna2024generalized} used a diffusion model to co-fold biomolecular assemblies.

In 2024, AlphaFold3 stripped away much of the equivariant/invariant machinery in favor of a lightweight diffusion model conditioned by a powerful \pairformer. This pattern was quickly replicated by a variety of works -- Boltz, Chai, and Protenix~\citep{wohlwend2024boltz, boitreaud2024chai, bytedance2025protenix}. ESMFold2~\citep{candido2026language} initialized a pair representation from a pLM and exclusively used triangular multiplication (instead of attention) to update the pair representation.

In monomer prediction, SimpleFold~\citep{wang2026simplefold} explored conditioning a flow matching decoder on a pLM. This showed strong performance on several monomer prediction tasks (including out-of-distribution tasks like orphan proteins).

\FloatBarrier

\section{All ablations}
\label{sec:app:ablations}
\begin{figure}
    \centering
    \includegraphics[width=0.9\linewidth]{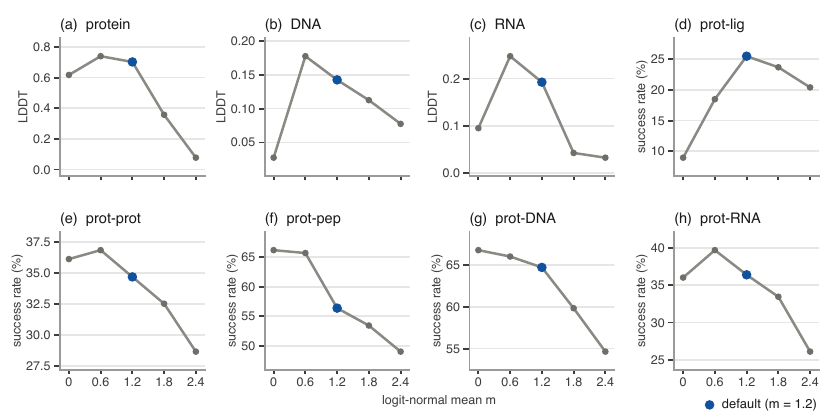}
    \caption{\textbf{Timestep sampling:} While logit-normal with logit-mean 0.6 slightly outperformed on monomer performance, it led to a drop in protein-ligand performance. Intuitively, global docking and local geometry are determined at different noise scales, so at fixed model capacity there is a tradeoff. The default $m = 1.2$ is highlighted.}
        \label{fig:ablation_timestep}
\end{figure}

\begin{figure}
        \centering
        \includegraphics[width=0.9\linewidth]{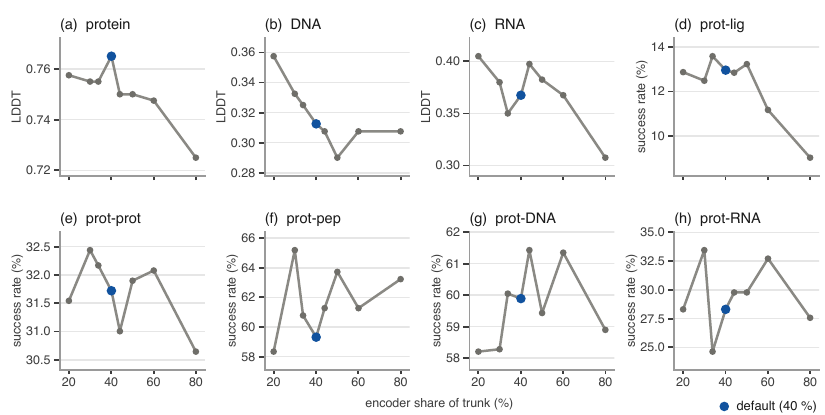}
        \caption{\textbf{Encoder--decoder allocation:} FoldBench results (best-of-one) as the encoder share of the trunk parameters varies at fixed total size. The default share of $40\%$ is highlighted.}
        \label{fig:ablation_encoder}
    \end{figure}

\begin{figure}
    \centering
    \includegraphics[width=0.9\linewidth]{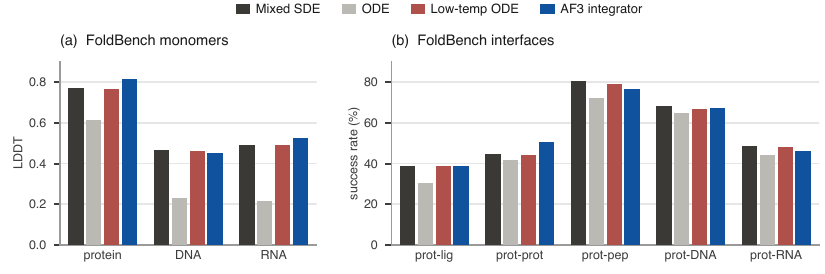}
    \caption{\textbf{Choice of integrator: }On most categories, AlphaFold3's EDM-style SDE either matches or outperforms flow-based methods.}
    \label{fig:ablation_integrator}
\end{figure}

\begin{figure}
    \centering
    \includegraphics[width=0.9\linewidth]{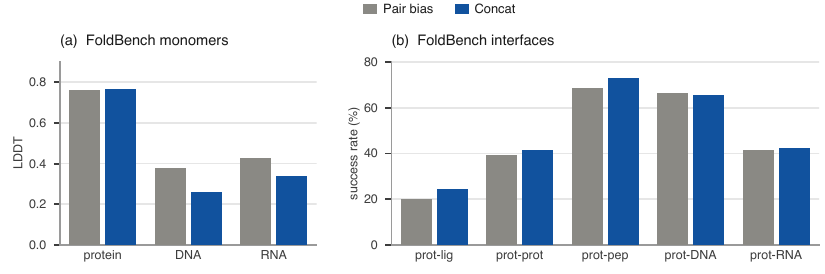}
    \caption{\textbf{Conditioning method: }We explored conditioning the diffusion model using an explicit pair representation without pair updates. Surprisingly, we found this helped significantly with monomer nucleic acids, but otherwise underperformed on most protein categories. We opted for the in-channel concatenation approach due to its simplicity.}
    \label{fig:ablation_pairbias}
\end{figure}

In addition to the ablations presented in the main text, Figures~\ref{fig:ablation_encoder}, \ref{fig:ablation_timestep} and~\ref{fig:ablation_integrator} show three further ablations, and Figure~\ref{fig:ablation_pairbias} breaks down the conditioning ablation of Table~\ref{tab:ablations}b by category.

\textbf{Encoder fraction: }At fixed parameter count, we vary the share of parameters devoted to the encoder. Note that because the decoder is run many times, a larger relative encoder is generally cheaper at inference. Figure~\ref{fig:ablation_encoder} shows that protein monomer lDDT peaks at an encoder share of about $40\%$, while protein-ligand success is flat between $20\%$ and $50\%$ and drops at larger shares.

\textbf{Timestep sampling: } The distribution used to sample $t$ is important for performance~\citep{sd3}. A complication specific to biomolecular structure prediction is that both the high and low noise regimes are important, as the former determines global pose and the latter determines local geometry. Figure~\ref{fig:ablation_timestep} shows that while there is an optimal range, there is a tradeoff between these decisions: a logit-normal mean of $0.6$ gives the best monomer and nucleic-acid lDDT, while $1.2$ gives the best protein-ligand success.

\textbf{Integrator: }We can choose the integration scheme post hoc. Figure~\ref{fig:ablation_integrator} compares a mixed-SDE, a full-distribution ODE, a ``low-temperature'' ODE using an accelerated solver~\citep{lu2025dpm}, and the integrator in AlphaFold3.
We find that the latter outperforms the plain ODE in every category and gives the best protein monomer lDDT and protein-protein success, while the mixed SDE and the low-temperature ODE are close to it elsewhere. We describe the integrators we explored below:

\begin{equation}
    d\mathbf{x}=\mathbf{v}_\theta(\mathbf{x}_t, t)\,dt\qquad \text{or}\qquad d\mathbf{x}=\left[\mathbf{v}_\theta(x_t, t) + \frac{g(t)^2}{2}\nabla_x\log p_t(\mathbf{x}_t)\right]\,dt + g(t)\,dW_t.
    \label{eq:ode_and_sde}
\end{equation}

for arbitrary $g(t)$.

\emph{Flow ODE: } Here, we integrate the standard ODE presented in Equation~\ref{eq:ode_and_sde}.

\emph{Mixed SDE: } We integrate the SDE presented in Equation~\ref{eq:ode_and_sde}, but we anneal down $\gamma$. This is common in generative protein modeling~\citep{proteina}, and biases the model towards higher probability generations at the cost of no longer sampling the full distribution.

\emph{AlphaFold3: }We use the variance exploding SDE where noise levels follow the Karras ladder $\sigma_i = \bigl[\sigma_{\max}^{1/\rho} + \tfrac{i}{N}(\sigma_{\min}^{1/\rho} - \sigma_{\max}^{1/\rho})\bigr]^{\rho}$ with $N = 200$, $\sigma_{\max} = 160$, $\sigma_{\min} = 4\times10^{-4}$, $\rho = 7$ and $\sigma_N \equiv 0$, all as ratios to $\sigma_{\mathrm{data}} = 16$\,\AA. Starting from $\mathbf{x}_0 = \sigma_0\boldsymbol{\epsilon}$, each step centers the current state, inflates the noise level to $\hat\sigma_i = (1+\gamma_i)\sigma_i$ with $\gamma_i = \gamma_0\,\mathbf{1}\!\left[\sigma_{i+1} > \gamma_{\min}/\sigma_{\mathrm{data}}\right]$, injects $\lambda\sqrt{\hat\sigma_i^2 - \sigma_i^2}\,\boldsymbol{\epsilon}_i$ to give $\tilde{\mathbf{x}}_i$, then takes one Euler step. With $t_i = 1/(1+\hat\sigma_i)$ the denoiser is $D = t_i\tilde{\mathbf{x}}_i + (1-t_i)\,\mathbf{v}_\theta(t_i\tilde{\mathbf{x}}_i, t_i)$, and the update collapses to
\begin{equation}
\mathbf{x}_{i+1} = \tilde{\mathbf{x}}_i + \eta\,\frac{\sigma_{i+1}-\hat\sigma_i}{1+\hat\sigma_i}\,\bigl[\tilde{\mathbf{x}}_i - \mathbf{v}_\theta(t_i\tilde{\mathbf{x}}_i,\, t_i)\bigr], \qquad t_i = \frac{1}{1+\hat\sigma_i}.
\label{eq:af3sampler}
\end{equation}
We use $\gamma_0 = 0.8$, $\gamma_{\min} = 1$\,\AA, $\lambda = 1.003$ and $\eta = 1.5$. The indicator switches the injection off once $\sigma_{i+1}$ falls below $\gamma_{\min}/\sigma_{\mathrm{data}}$, so the tail of every trajectory is deterministic; and the network is never evaluated on the variance-exploding state itself but on $t_i\tilde{\mathbf{x}}_i$, which stays of order one even at $\sigma = 160$.

\emph{Low-temperature ODE sampler: } One advantage of ODE samplers compared to SDEs is we can use accelerated samplers like~\citep{lu2022dpm, lu2025dpm}. These solvers exploit the semilinear structure of an ODE to reduce the number of function calls. However, a disadvantage is we cannot take advantage of the mixed-SDE ``low-temperature'' sampling used in~\citep{proteina}, which anneals the effect of noise and biases the model using a score term. This is particularly important because \ourmodel{}'s conditioning is much less FLOP-heavy than \pairformer{} models, so the posterior structure has higher variance.

We instead introduce a low-temperature ODE, shown in red in Figure~\ref{fig:ablation_integrator}. While this underperforms the AlphaFold3 sampler, it recovers essentially all of the mixed-SDE performance, making it an interesting direction for situations where number of function calls is an important bottleneck (e.g., metagenomic screening). Our approach computes the velocity corresponding to a scaled score, appealing to the same intuition as gamma-sharpening used in CFG. Explicitly:

\begin{equation}
s_\theta(x,t)
= \frac{t\,v_\theta(x,t)-x}{1-t},
\qquad
\tilde v_\theta(x,t)
= v_\theta(x,t)+\frac{(w-1)(1-t)}{t}s_\theta(x,t)
= w\,v_\theta(x,t)-\frac{w-1}{t}x,
\label{eq:lowtemp-velocity}
\end{equation}

\begin{figure}[t]
\centering
\begin{minipage}[t]{0.6\linewidth}
    \vspace{0pt}
    \centering
    \includegraphics[width=\linewidth]{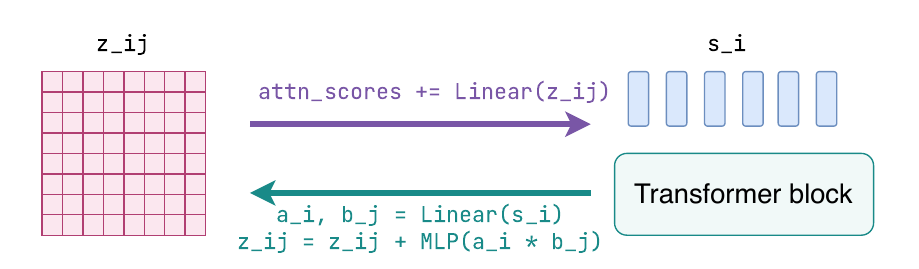}
\end{minipage}\hfill
\begin{minipage}[t]{0.33\linewidth}
    \vspace{0pt}
    \hrule height \heavyrulewidth
    \vspace{2pt}
    {\scriptsize\bfseries Low-temperature ODE algorithm\par}
    \vspace{2pt}
    \hrule height \lightrulewidth
    \begin{lstlisting}[
        style=odecode,
        basicstyle=\ttfamily\tiny,
        frame=none,
        aboveskip=3pt,
        belowskip=3pt
    ]
x = normal(shape)
for t, t_next in pairwise(times):
    v = v_theta(x, t, c)
    if w > 1 and t >= t_min:
        score = (t * v - x) / (1 - t)
        v += (w - 1) * (1 - t) / t * score
    x += (t_next - t) * v
return x
    \end{lstlisting}
    \hrule height \heavyrulewidth
\end{minipage}

\caption{\textbf{Pair-bias architecture and low-temperature sampling.} \emph{Left:} The pair representation receives low-rank updates from sequence transformer blocks and biases attention logits in subsequent blocks. \emph{Right:} The low-temperature ODE sampler recovers the score from the predicted velocity and scales it by $w$, then uses this to reconstruct the velocity.}
\label{fig:pairbias_arch}
\label{alg:lowtemp-ode}
\end{figure}

This is a heuristic, and we rely on empirical performance in our ablation. Figure~\ref{alg:lowtemp-ode} shows pseudocode for this integrator. We note a similar method is developed in~\citep{xu2025temporal}.

\textbf{Details on pair-bias conditioning: }We can decouple the pair bias from the triangular updates. We introduce an architectural primitive shown in Figure~\ref{fig:pairbias_arch}, where the pair representation is updated by a single sequence transformer. We then condition the diffusion decoder just as AlphaFold3 does, by biasing attention logits in the diffusion transformer. As shown in Figure~\ref{fig:ablation_pairbias}, while we see some promising performance on categories like nucleic acids, on the whole it underperforms on proteins. For this reason, we focus on in-channel concatenation, though finding more efficient architectures that encode the pairwise inductive bias is an intriguing future direction.

\FloatBarrier
\section{Sample visualizations}

\FloatBarrier
\section{Super Large Protein Assemblies}
\label{sec:app:large}

\begin{figure}[!htbp]
\centering
\includegraphics[width=\linewidth,height=0.82\textheight,keepaspectratio]{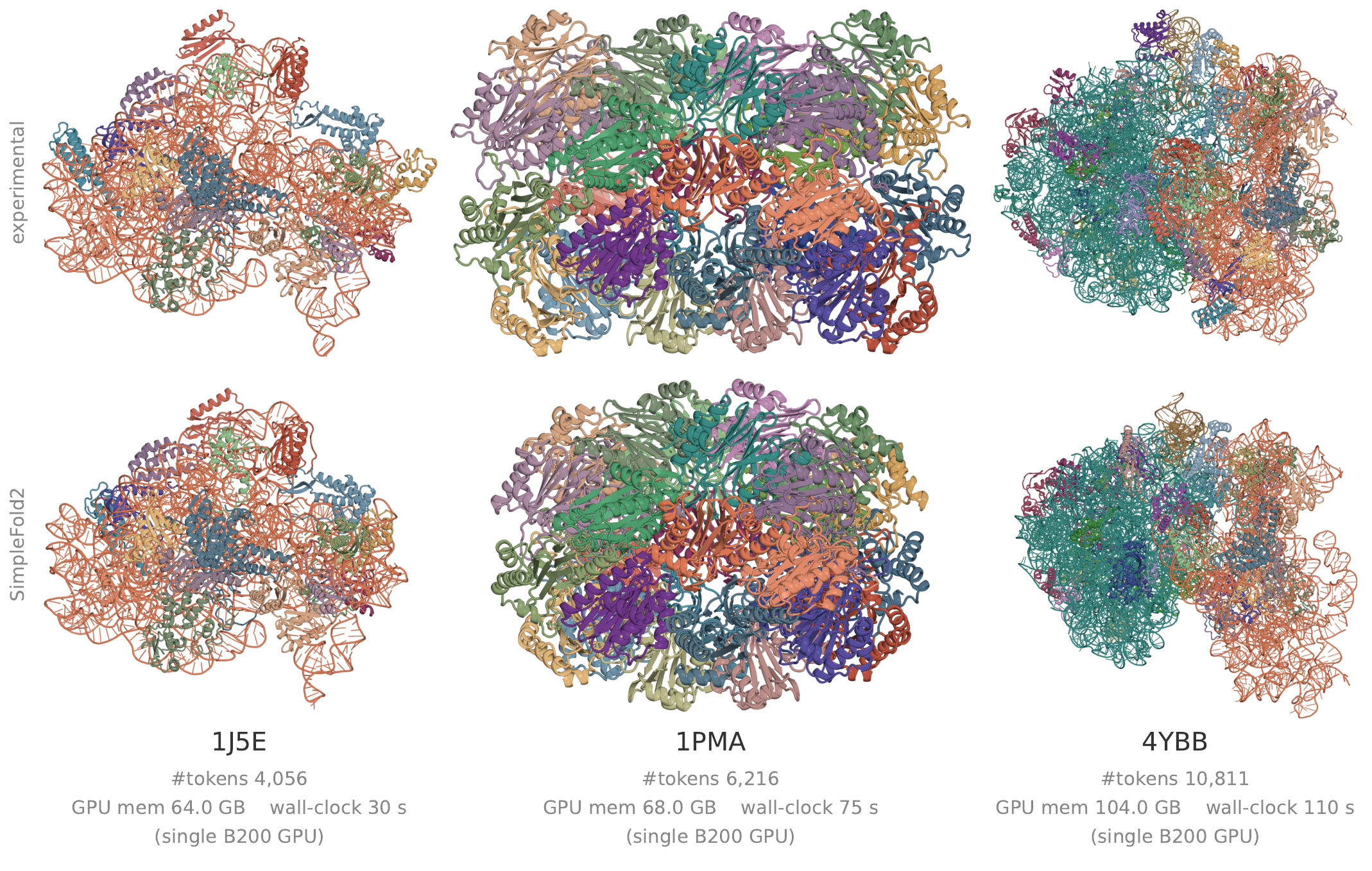}
\caption{Examples of \ourmodel{} predictions on large protein assemblies. They show that \ourmodel{} can run inference at these sizes on a single GPU. Each panel shows the best sample by TM-score against the experimental structure; sampling settings are given below.}
\label{fig:large1}
\end{figure}

Figure~\ref{fig:large1} shows predictions for three large assemblies: the 30S ribosomal subunit 1J5E ($4{,}056$ tokens, TM-score $0.91$), the 20S proteasome 1PMA ($6{,}216$ tokens, $28$ chains from two distinct sequences, TM-score $0.82$) and 4YBB ($10{,}811$ tokens, TM-score $0.63$).

\textbf{Sampling.} All three predictions use a \ourmodel{} model at the XL scale (Table~\ref{tab:sf2-scale-arch}) with the AlphaFold3 sampler of Appendix~\ref{sec:app:ablations} at $600$ steps ($\sigma_{\max}=160$, $\sigma_{\min}=4\times10^{-4}$, $\rho=7$, $\gamma_0=0.8$, $\gamma_{\min}=1$\,\AA, noise scale $1.003$, step scale $\eta=1.5$) and self-conditioning. Inputs are single sequences, with no MSA and no templates. Inference runs in bf16 with fused adaLN kernels and \texttt{torch.compile} on one NVIDIA B200 GPU per target.

\textbf{Chain-separation guidance (1PMA only).} 1PMA has $28$ chains but only two distinct sequences, and without guidance copies of the same chain tend to be placed on top of each other. For this target we apply two training-free potentials to the denoiser's clean estimate before each Euler step; neither uses the experimental structure. (i) An inter-chain centroid constraint: whenever the centroids of two chains are closer than $0.6\,(R_{g,i}+R_{g,j})$, where the radii of gyration are taken from the current prediction, the two chains are translated apart rigidly ($20$ projection steps of size $0.3$, active for $t\in[0,0.9]$). (ii) A Vina-style inter-chain steric repulsion with weight $0.1$ ($20$ gradient steps of size $0.1$, buffer $0.225$, neighbour-list skin $1.0$, list rebuilt every $10$ steps). 1J5E and 4YBB are sampled without guidance.

\FloatBarrier

\section{Model Configurations}
\label{sec:app:model-configs}
Table~\ref{tab:sf2-scale-arch} shows architectural settings for our model family. The atom encoder and decoder both use sliding window attention (window size 128) due to the large context size. We scale the atom decoder to atom encoder ratio as we scale the model, along with all hidden dimensions.

\begin{table*}[!htbp]
\centering
\small
\begin{tabular*}{0.78\textwidth}{@{\extracolsep{\fill}}lrrrr@{}}
\toprule
& \textbf{S} & \textbf{M} & \textbf{L} & \textbf{XL} \\
\midrule
\multicolumn{5}{@{}l}{\textbf{Width}} \\
Token dimension       & 768  & 1024 & 1280 & 2048 \\
Token attention heads & 12   & 16   & 20   & 32   \\
Atom dimension        & 256  & 384  & 512  & 768  \\
Atom attention heads  & 4    & 6    & 8    & 12   \\
Head dimension        & 64   & 64   & 64   & 64   \\
Token/atom width ratio & 3.0 & 2.7  & 2.5  & 2.7  \\

\addlinespace[0.5em]
\multicolumn{5}{@{}l}{\textbf{Depth and allocation}} \\
Encoding trunk blocks & 8    & 12   & 16   & 20   \\
Flow trunk blocks     & 8    & 12   & 16   & 28   \\
Total token blocks    & 16   & 24   & 32   & 48   \\
Encoding share        & 50\% & 50\% & 50\% & 42\% \\
Flow/encoding ratio   & 1.0  & 1.0  & 1.0  & 1.4  \\
Atom encoder blocks   & 2    & 2    & 2    & 2    \\
Atom decoder blocks   & 2    & 3    & 4    & 6    \\
Total atom blocks     & 4    & 5    & 6    & 8    \\
Atom dec./enc.\ ratio & 1.0  & 1.5  & 2.0  & 3.0  \\

\addlinespace[0.5em]
\multicolumn{5}{@{}l}{\textbf{Scale and training}} \\
Parameters            & 155M & 411M & 856M & 3.3B \\
Parameters vs.\ S      & 1.0$\times$ & 2.7$\times$ & 5.5$\times$ & 21$\times$ \\
Velocity dimension    & 256  & 384  & 512  & 768  \\
\bottomrule
\end{tabular*}

\caption{\textbf{\ourmodel{} model-scale ladder.} We show relevant architectural differences between all model scales. All models are conditioned using the E1-600M (with MSA) and ESMC-6B models. We do not include these in the parameter counts. }
\label{tab:sf2-scale-arch}
\end{table*}

\FloatBarrier

\section{Inference Configuration for Test-time Scaling}
\label{sec:tts-config}

For the test-time scaling experiments, we follow the official implementations of OpenFold3-p2 and ESMFold2 described in their publications. Table~\ref{tab:tts-config} collects the settings that affect accuracy or cost. All three models follow the AlphaFold3 per-seed protocol where one encoding-trunk pass per seed feeds $5$ diffusion samples that share that seed's MSA subsample and trunk latent. The trunk dominates cost for OpenFold3-p2 and ESMFold2.

\paragraph{OpenFold3-p2.}
Run from the stock \texttt{predict} preset at full \texttt{32-true} precision
with $10$ recycles, the PAE head enabled, and the official MSA depth caps
($50{,}000$ UniProt, $10{,}000$ UniRef90, $5{,}000$ MGnify, and the effectively
unbounded BFD/CFDB/BFD-UniRef limits). Diffusion emits $5$ samples per trunk
pass, matching the per-seed protocol above, and the model runs on its default accelerated attention path (DeepSpeed Evoformer attention). We did not use faster triangle kernels such as cuEquivariance~\citep{nvidia_cuequivariance}, or bf16 inference, which could speed it up further. Its command-line tool also enables TF32 matrix multiplication, which the per-seed costs in Appendix~\ref{sec:app:cost} do not use.

\paragraph{ESMFold2.}
We use $10$ recycling loops and $68$ diffusion sampling steps, the paper's stated
default. MSA depth is capped at $1{,}024$ and a $10\%$ MSA column mask. Execution uses the
fused Triton kernel backend, which accelerates the inference efficiency as documented in the official GitHub repository.

\paragraph{SimpleFold2.}
We follow the sampler as mentioned in Appendix~\ref{sec:app:ablations} with ($\sigma_{\max}=160$,
$\sigma_{\min}=4\times10^{-4}$, $\rho=7$, $\sigma_{\text{data}}=16$,
$\gamma_0=0.8$, $\gamma_{\min}=1$, noise scale $1.003$, step scale $1.5$) at $100$ sampling steps. Each sampler call draws its own MSA subsample, so seeds differ in both the MSA draw and the flow noise. We run SimpleFold2 with bf16 and \texttt{torch.compile} on the trunks.

\begin{table}[!htbp]
\centering
\small
\begin{tabular}{@{}llll@{}}
\toprule
 & SimpleFold2 & OpenFold3-p2 & ESMFold2 \\
\midrule
Trunk passes (recycles) & 1 (0) & 11 (10) & 11 (10) \\
Sampling steps                  & 100 & 200 & 68 \\
Diffusion samples per seed      & 5 & 5 & 5 \\
MSA depth                       & 8 & official caps & 1{,}024 \\
Precision                       & bf16 & fp32 & bf16 \\
Execution path                  & \texttt{torch.compile} & DeepSpeed attention & fused Triton \\
\bottomrule
\end{tabular}
\caption{Inference configuration in test-time scaling experiments}
\label{tab:tts-config}
\end{table}

\FloatBarrier

\section{Test-time scaling: antibody--antigen and protein--protein}
\label{app:tts-extra}

\begin{figure}[htbp]
\centering
\includegraphics[width=\linewidth]{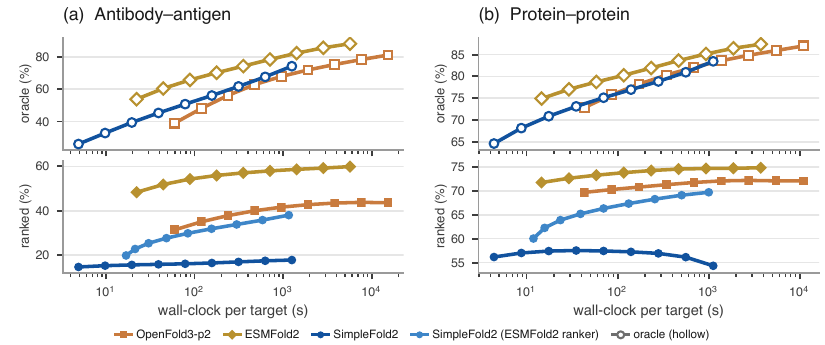}
\caption{Inference-time scaling on FoldBench (a) antibody--antigen and (b) protein--protein: success rate (DockQ $\ge 0.23$, with DockQv2 for protein--protein) against single-card GPU-seconds per target including ranking (log scale), for $k$ independently drawn seeds of $5$ samples each. The top row shows the oracle (best sample, hollow markers) and the bottom row the confidence-ranked sample (filled markers), using each model's own ranker and, for \ourmodel{}, also the ESMFold2 ranker.}
\label{fig:tts-extra}
\end{figure}

\FloatBarrier

\section{Baseline sources}
\label{sec:app:baselines}

Table~\ref{tab:baseline-sources} lists where every baseline number comes from. Where we hold per-sample results, we compute ranked and oracle success ourselves on our target sets, ranking each model's samples by its own confidence score. Where we use published values, they are top-1 predictions under the source's ranking rule and on its own set of targets, so they have no oracle bar and are comparable only with ranked results. The FoldBench values for AlphaFold3, Protenix-v1, Chai-1 and Boltz-1 all come from one source, so they share one set of targets. All \ourmodel{} results are from our own runs. For interfaces with DNA or RNA we score every model with DockQv2. ``\ourmodel{} (ESMFold2 ranker)'' denotes \ourmodel{}'s own samples ranked by the ESMFold2 confidence head (Section~\ref{sec:exp-tts}).

\begin{table}[h]
\centering
\footnotesize
\setlength{\tabcolsep}{4pt}
\begin{tabularx}{\linewidth}{@{}llX@{}}
\toprule
Benchmark & Model & Source \\
\midrule
Runs N' Poses & AlphaFold3, Protenix-v1, Chai-1, Boltz-1, Boltz-1x & per-sample; released with OpenFold3-p2~\citep{openfold3-preview} \\
 & OpenFold3-p2 & per-sample; OpenFold3-p2 release \\
 & ESMFold2 (MSA and single sequence) & per-sample; our runs \\
\midrule
FoldBench & AlphaFold3, Protenix-v1, Chai-1, Boltz-1 & published; \citet{candido2026language}, Figs.~S6--S7 \\
 & OpenFold3-p2 & per-sample; OpenFold3-p2 release, our runs for protein-ligand and antibody-antigen \\
 & ESMFold2 (MSA and single sequence) & per-sample; our runs \\
\midrule
OpenBind & all baselines & published; OpenBind leaderboard~\citep{nelen2026first} \\
\bottomrule
\end{tabularx}
\caption{Source of every baseline number. Per-sample: we hold the individual predictions or their scores. Published: an aggregate top-1 value taken from the cited work.}
\label{tab:baseline-sources}
\end{table}

\FloatBarrier

\section{Inference cost}
\label{sec:app:cost}

\textbf{Setup.} We time one seed per model, i.e.\ one trunk pass followed by $5$ diffusion samples, on one NVIDIA H100 (80\,GB). Each model runs in its default configuration (Appendix~\ref{sec:tts-config}): \ourmodel{} in bf16 with \texttt{torch.compile} and $100$ sampling steps, OpenFold3-p2 in fp32 with $10$ recycles ($11$ trunk passes) and $200$ steps, and ESMFold2 in bf16 with its fused Triton kernels, $10$ loops ($11$ trunk passes) and $68$ effective steps. Each test set of the test-time scaling experiments (FoldBench protein-protein, protein-ligand, protein-DNA and antibody-antigen, and Runs N' Poses) contributes $36$ targets stratified by size, and we average over the targets per test set. Times include the pLMs and exclude MSA search and per-target data preparation. Table~\ref{tab:cost-breakdown} gives the cost of each component.

\begin{table}[h]
\centering
\footnotesize
\setlength{\tabcolsep}{4pt}
\begin{tabular}{@{}lcccccc@{}}
\toprule
H100-seconds per seed & pLM & Trunk & Diffusion & Confidence & Other & Total \\
\midrule
\ourmodel{} (1 trunk pass) & 0.24 & 0.01 & 3.06 & 0.63 & 0.39 & 4.34 \\
OpenFold3-p2 (11 trunk passes, default) & -- & 24.30 & 16.76 & 0.71 & 1.00 & 42.77 \\
OpenFold3-p2 (1 trunk pass) & -- & 2.21 & 16.76 & 0.71 & 1.00 & 20.69 \\
ESMFold2 (11 trunk passes, default) & 0.08 & 7.16 & 6.64 & 0.15 & 1.64 & 15.67 \\
ESMFold2 (1 trunk pass) & 0.08 & 0.65 & 6.64 & 0.15 & 1.64 & 9.16 \\
\bottomrule
\end{tabular}
\caption{Per-seed inference cost by component, averaged over the five test sets. Trunk is \ourmodel{}'s encoder and the baselines' trunk passes, including their MSA and template modules. Other is input processing and overhead. OpenFold3-p2 uses no pLM.}
\label{tab:cost-breakdown}
\end{table}

\textbf{Fewer trunk passes and no MSA.} Table~\ref{tab:cost-variants} shows how cost and accuracy change when the baselines run fewer trunk passes or no MSA. With a single trunk pass, OpenFold3-p2 and ESMFold2 still cost about $5\times$ and $2\times$ as much per seed as \ourmodel{}, and both lose accuracy: $7.7$ points of protein-protein success each, and $13.5$ and $12.8$ points on Runs N' Poses. With $5$ loops, ESMFold2 is close to its default accuracy at $12.4$\,s per seed, about $3\times$ the cost of a \ourmodel{} seed. Without its MSA and templates, OpenFold3-p2 fails on every benchmark while saving only $1.6\%$ of its time, and without its MSA ESMFold2 loses $7.9$ points of protein-protein success and $0.04$ monomer lDDT.

\begin{table}[h]
\centering
\footnotesize
\setlength{\tabcolsep}{4pt}
\begin{tabular}{@{}lcccc@{}}
\toprule
Setting & \shortstack{Cost per seed\\(H100-s)} & \shortstack{Prot--prot\\SR (\%)} & \shortstack{Monomer\\lDDT} & \shortstack{Runs N' Poses\\SR (\%)} \\
\midrule
OpenFold3-p2, default & 42.8 & 71.2 & 0.881 & 60.8 \\
OpenFold3-p2, no recycling & 20.7 & 63.5 & 0.844 & 47.3 \\
OpenFold3-p2, no MSA or templates & 42.1 & 16.2 & 0.394 & 0.7 \\
\midrule
ESMFold2, 0 loops & 9.2 & 65.3 & 0.854 & 52.3 \\
ESMFold2, 1 loop & 9.8 & 71.4 & 0.871 & 60.3 \\
ESMFold2, 5 loops & 12.4 & 71.8 & 0.882 & 64.6 \\
ESMFold2, default (10 loops) & 15.7 & 73.0 & 0.884 & 65.1 \\
ESMFold2, no MSA & 14.3 & 65.1 & 0.843 & 64.7 \\
\midrule
\ourmodel{}-3B, default & 4.3 & 55.7 & 0.834 & 64.6 \\
\bottomrule
\end{tabular}
\caption{Cost and accuracy of the baselines with fewer trunk passes or without an MSA, and of \ourmodel{} in its default configuration. Accuracy is the average over $25$ samples per target, for each model on the targets it scored ($259$--$279$ protein-protein interfaces and $329$--$331$ protein monomers from FoldBench, $1{,}730$--$1{,}735$ Runs N' Poses pairs). ESMFold2 with $n$ loops runs $n+1$ trunk passes. }
\label{tab:cost-variants}
\end{table}

\textbf{Confidence module.} The confidence module scores each sample once, which adds $0.55$--$0.69$\,s per seed of five samples at benchmark sizes (Table~\ref{tab:cost-breakdown}). Its four blocks update an $L \times L \times 64$ pair representation with triangle multiplication. On one H100 it fits complexes of up to about $3.2$k tokens as deployed and $4.5$k with the pLMs moved to the host, and takes $0.9$\,s per structure at $3$k tokens; on a B200 it fits $7$--$8$k tokens and takes $1.8$\,s per structure at $5$k tokens.

\FloatBarrier

\FloatBarrier

\section{Training compute}
\label{sec:app:train-compute}

Training the \ourmodel{}-3B model evaluated in Section~\ref{sec:exp} took $4.7\times10^{21}$ matrix-multiplication FLOPs and $10.2$k B200-hours on $64$ B200 GPUs: $3.6\times10^{21}$ FLOPs and $7.6$k B200-hours for the first phase at crop $384$, $0.4\times10^{21}$ and $1.0$k for the second at crop $640$, and $0.7\times10^{21}$ and $1.7$k for the third at crop $768$. We count FLOPs per training structure with PyTorch's FLOP counter at the training geometry of each phase, including every replicated noise level, the activation recomputation, the backward pass and the self-conditioning pass, and measure B200-hours from the allocated job time. The frozen pLMs run on the fly and account for $3\%$ of these FLOPs. Training the confidence module took another $4.3$k B200-hours on $64$ B200 GPUs for the $5$k steps of the checkpoint we use. For comparison, we estimate $8.0\times10^{21}$ FLOPs for OpenFold3-p2 and $7.5\times10^{21}$ for ESMFold2 from their reported training configurations, counted the same way. None of these numbers includes the pretraining of the pLMs: $2.4\times10^{23}$ FLOPs for ESMC-6B, which ESMFold2 also uses, and about $1.4\times10^{22}$ for E1-600M (our estimate from its $4$ trillion training tokens).

Table~\ref{tab:rung-flops} gives the training compute of the model sizes in Table~\ref{tab:ablations}c and Fig.~\ref{fig:intro}c at the $70$k steps at which they are compared. The 3B model was trained with $64$ structures per step against $32$ for the smaller sizes, so at equal steps it used twice the compute it would have used at their batch size.

\begin{table}[h]
\centering
\footnotesize
\begin{tabular}{@{}lcccc@{}}
\toprule
Size & Trunk parameters & Structures per step & \shortstack{Training FLOPs\\at $70$k steps} & \shortstack{without the\\pLMs} \\
\midrule
S & 155M & 32 & $5.3\times10^{19}$ & $3.4\times10^{19}$ \\
M & 411M & 32 & $1.0\times10^{20}$ & $8.2\times10^{19}$ \\
L & 856M & 32 & $1.9\times10^{20}$ & $1.7\times10^{20}$ \\
XL (3B) & 3.3B & 64 & $1.3\times10^{21}$ & $1.2\times10^{21}$ \\
\bottomrule
\end{tabular}
\caption{Training compute of the model sizes in Table~\ref{tab:ablations}c and Fig.~\ref{fig:intro}c at $70$k steps, counted as above. The last column leaves out the forward passes of the frozen pLMs.}
\label{tab:rung-flops}
\end{table}

\FloatBarrier
\applefootnote{ \textcolor{textgray}{\sffamily Apple and the Apple logo are trademarks of Apple Inc., registered in the U.S. and other countries and regions.}}

\end{document}

%% file: apple_preamble.tex
\usepackage{amsmath}
\usepackage{enumerate}
\usepackage{algorithm}
\usepackage{algpseudocode}
\usepackage{amsfonts}
\usepackage{amsthm}
\usepackage{cleveref}
\usepackage{diagbox}
\usepackage{colortbl}
\usepackage{amssymb}
\usepackage{xspace}
\usepackage{wrapfig}
\usepackage{adjustbox}
\usepackage{tabularx}
\usepackage{booktabs}
\usepackage{mathtools}
\usepackage{tikz}
\usepackage{enumitem}
\usepackage{silence}
\usepackage{dsfont}
\usepackage[table]{xcolor}
\usepackage[dvipsnames]{xcolor}
\usepackage{multirow}
\usepackage{makecell}
\usepackage{xfakebold}
\input{math_commands}

\definecolor{textgray}{HTML}{6E6E73}
\usetikzlibrary{positioning, calc}
\usetikzlibrary{decorations.pathmorphing}

\makeatletter
\patchcmd{\wrong@fontshape}{\@gobbletwo}{}{}{}
\makeatother
\numberwithin{equation}{section}
\makeatletter
\AtBeginDocument{
  \urlstyle{sf}
  
}
\makeatother

\definecolor{light}{RGB}{125, 125, 125}
\crefname{tcb@cnt@pbox}{code}{code}
\Crefname{tcb@cnt@pbox}{Code}{Code}
\crefname{assumption}{assumption}{assumption}
\Crefname{assumption}{Assumption}{Assumptions}

\newtcolorbox[auto counter]{pbox}[2][]{
  colback=white,
  title=Code~\thetcbcounter: #2,
  #1,fonttitle=\sffamily,
  fontupper=\sffamily,
  arc=2pt,
  colframe=bgcolor,
  coltitle=fgcolor,
  colbacktitle=bgcolor,
  toptitle=0.25cm,
  bottomtitle=0.125cm
}

\makeatletter
\newcommand\applefootnote[1]{%
  \begingroup
  \renewcommand\thefootnote{}%
  \renewcommand\@makefntext[1]{\noindent##1}%
  \footnote{#1}%
  \addtocounter{footnote}{-1}%
  \endgroup
}
\makeatother

\definecolor{cverbbg}{gray}{0.90}

%% file: math_commands.tex
\usepackage{amsmath,amsfonts,bm}

\def\eqref#1{equation~\ref{#1}}

\def\1{\bm{1}}

\DeclareMathAlphabet{\mathsfit}{\encodingdefault}{\sfdefault}{m}{sl}
\SetMathAlphabet{\mathsfit}{bold}{\encodingdefault}{\sfdefault}{bx}{n}

